%% file: main.tex
\pdfoutput=1
\documentclass[11pt,a4paper]{article}

\usepackage[T1]{fontenc}
\usepackage[utf8]{inputenc}
\usepackage[margin=2.6cm]{geometry}
\usepackage{amsmath,amsthm}
\usepackage[mono=false]{libertine}
\usepackage[libertine]{newtxmath}
\usepackage[round,authoryear]{natbib}
\usepackage{booktabs,longtable,array,multirow}
\usepackage{xcolor}
\usepackage{graphicx}
\usepackage{tikz}
\usetikzlibrary{arrows.meta,positioning,calc,fit,backgrounds,shapes.geometric}
\usepackage{pgfplots}
\usepgfplotslibrary{fillbetween,groupplots}
\pgfplotsset{compat=1.18, table/col sep=comma}
\usepackage{pgfplotstable}
\pgfplotstableset{col sep=comma}
\usepackage{microtype}
\usepackage[section]{placeins}
\usepackage{caption}
\usepackage[hidelinks]{hyperref}

\definecolor{cInk}{HTML}{1A1A1A}
\definecolor{cGold}{HTML}{B8860B}
\definecolor{cGoldDeep}{HTML}{8C6508}
\definecolor{cGoldPale}{HTML}{F5EBD3}
\definecolor{cMute}{HTML}{8A8A8A}
\definecolor{cRule}{HTML}{D9C28A}

\theoremstyle{plain}
\newtheorem{proposition}{Proposition}
\theoremstyle{definition}
\newtheorem{definition}{Definition}

\newcommand{\logit}{\operatorname{logit}}
\newcommand{\E}{\mathbb{E}}

\newcommand{\Cov}{\operatorname{Cov}}

\input{results_macros}

\input{forest_height}
\title{Recursive Self-Improvement of Large Language Models:\\ A Meta-Analysis}
\author{Eduardo C. Garrido-Merch\'an\\
\small Universidad Pontificia Comillas, Madrid, Spain\\
\small \texttt{ecgarrido@comillas.edu}}
\date{}

\begin{document}
\maketitle

\input{sections/abstract}
\input{sections/intro}
\input{sections/background}
\input{sections/rsi}
\input{sections/formulation}
\input{sections/methods}
\input{sections/experiments}
\input{sections/discussion}
\input{sections/conclusion}

\bibliographystyle{plainnat}
\bibliography{references}

\appendix
\input{sections/appendix}

\end{document}

%% file: results_macros.tex
\newcommand{\AdjRFive}{3}
\newcommand{\AdjRFour}{22}
\newcommand{\AdjROne}{93}
\newcommand{\AdjRThree}{64}
\newcommand{\AdjRTwo}{80}
\newcommand{\AgreeThree}{85.1}
\newcommand{\AgreeTwo}{91.0}
\newcommand{\BalIncThree}{0.03}

\newcommand{\BalIncThreeP}{0.315}
\newcommand{\BalIncTwo}{0.07}
\newcommand{\BalIncTwoDF}{4.8}
\newcommand{\BalIncTwoP}{0.072}
\newcommand{\BalLinThree}{0.68}
\newcommand{\BalOne}{0.23}

\newcommand{\BalSeries}{31}
\newcommand{\BalStudies}{10}
\newcommand{\BalThree}{0.33}
\newcommand{\BalThreeHi}{0.55}

\newcommand{\BalTwo}{0.30}

\newcommand{\CodebookNgroups}{11}
\newcommand{\CodebookNvars}{54}
\newcommand{\ContamCheck}{5}
\newcommand{\DiscSelf}{0.15}
\newcommand{\DiscSelfHi}{0.43}
\newcommand{\DiscSelfLo}{\ensuremath{-}0.14}
\newcommand{\DiscSelfP}{0.257}
\newcommand{\DiscSelfS}{36}
\newcommand{\DiscSelfSelfS}{10}
\newcommand{\DualAmbig}{64}

\newcommand{\DualExactZero}{100}
\newcommand{\DualMatched}{83}

\newcommand{\DualNstudies}{11}
\newcommand{\DualSeriesOne}{105}
\newcommand{\DualSeriesTwo}{137}

\newcommand{\ExclData}{19}

\newcommand{\ExclTeacher}{8}

\newcommand{\FTExcluded}{34}
\newcommand{\FTIncluded}{55}
\newcommand{\FrameN}{134}
\newcommand{\FrameNdb}{127}
\newcommand{\FrameNseed}{7}
\newcommand{\FulltextN}{89}
\newcommand{\FunnelOut}{22}
\newcommand{\GainQone}{1.2}
\newcommand{\GainQthree}{9.6}

\newcommand{\HolmLoop}{0.046}

\newcommand{\IncOne}{0.11}
\newcommand{\IncThree}{0.04}
\newcommand{\IncTwo}{0.04}
\newcommand{\IsqB}{45}
\newcommand{\IsqTot}{94}
\newcommand{\IsqW}{49}

\newcommand{\JointSelf}{0.27}
\newcommand{\JointSelfHi}{0.43}
\newcommand{\JointSelfLo}{0.11}

\newcommand{\KappaThree}{0.75}
\newcommand{\KappaTwo}{0.81}
\newcommand{\LooHi}{0.36}
\newcommand{\LooLo}{0.33}
\newcommand{\LrDiff}{\ensuremath{-}0.10}
\newcommand{\LrDiffHi}{0.05}
\newcommand{\LrDiffLo}{\ensuremath{-}0.26}

\newcommand{\MedianGain}{3.8}

\newcommand{\ModBase}{\ensuremath{-}0.06}

\newcommand{\ModBaseP}{0.054}

\newcommand{\ModLoopOnline}{0.30}
\newcommand{\ModLoopOnlineHi}{0.58}
\newcommand{\ModLoopOnlineLo}{0.03}

\newcommand{\ModMath}{0.19}
\newcommand{\ModMathHi}{0.44}
\newcommand{\ModMathLo}{\ensuremath{-}0.06}

\newcommand{\ModNeg}{0.23}
\newcommand{\ModNegHi}{0.39}
\newcommand{\ModNegLo}{0.07}

\newcommand{\ModQwen}{0.23}
\newcommand{\ModQwenHi}{0.42}
\newcommand{\ModQwenLo}{0.03}

\newcommand{\ModSelf}{0.30}
\newcommand{\ModSelfHi}{0.47}
\newcommand{\ModSelfLo}{0.12}

\newcommand{\ModSelfTask}{\ensuremath{-}0.08}
\newcommand{\ModSelfTaskHi}{0.09}
\newcommand{\ModSelfTaskLo}{\ensuremath{-}0.25}

\newcommand{\ModSingle}{\ensuremath{-}0.15}
\newcommand{\ModSingleHi}{\ensuremath{-}0.02}
\newcommand{\ModSingleLo}{\ensuremath{-}0.29}

\newcommand{\ModSize}{0.01}
\newcommand{\ModSizeHi}{0.08}
\newcommand{\ModSizeLo}{\ensuremath{-}0.06}

\newcommand{\ModStopping}{0.00}

\newcommand{\ModTuning}{0.14}
\newcommand{\ModTuningHi}{0.38}
\newcommand{\ModTuningLo}{\ensuremath{-}0.10}

\newcommand{\MuDF}{53.0}
\newcommand{\MuHat}{0.35}

\newcommand{\MuHi}{0.44}

\newcommand{\MuLo}{0.26}

\newcommand{\MuOR}{1.42}
\newcommand{\MuORHi}{1.56}
\newcommand{\MuORLo}{1.29}

\newcommand{\MuSE}{0.046}
\newcommand{\NArms}{247}
\newcommand{\NComputeMatchedArm}{10}
\newcommand{\NEffects}{720}
\newcommand{\NModTested}{19}
\newcommand{\NRows}{1642}

\newcommand{\NStudies}{55}

\newcommand{\NStudiesMultiStratum}{9}

\newcommand{\NStudiesRecent}{37}

\newcommand{\OnExtK}{14}
\newcommand{\OnExtS}{3}
\newcommand{\OnK}{204}
\newcommand{\OnLabK}{78}
\newcommand{\OnLabS}{8}
\newcommand{\OnMixedK}{67}
\newcommand{\OnMixedS}{5}

\newcommand{\OnSelfK}{123}

\newcommand{\OnSelfS}{10}
\newcommand{\OnSelfVsOther}{0.19}
\newcommand{\OnSelfVsOtherDF}{5.8}
\newcommand{\OnSelfVsOtherHi}{0.53}
\newcommand{\OnSelfVsOtherLo}{\ensuremath{-}0.16}
\newcommand{\OnSelfVsOtherP}{0.229}
\newcommand{\PassKLarge}{7}
\newcommand{\PeakLast}{72}

\newcommand{\PetN}{\ensuremath{-}0.43}
\newcommand{\PetNHi}{2.23}
\newcommand{\PetNLo}{\ensuremath{-}3.10}

\newcommand{\PetSlope}{\ensuremath{-}0.01}
\newcommand{\PetSlopeHi}{0.49}
\newcommand{\PetSlopeLo}{\ensuremath{-}0.50}

\newcommand{\PiHi}{1.25}

\newcommand{\PiLo}{\ensuremath{-}0.55}

\newcommand{\RD}{6.2}
\newcommand{\RDHi}{7.9}
\newcommand{\RDLo}{4.6}

\newcommand{\RmDiff}{\ensuremath{-}0.01}

\newcommand{\RmDiffHi}{0.10}
\newcommand{\RmDiffLo}{\ensuremath{-}0.12}
\newcommand{\RmDiffP}{0.859}

\newcommand{\RmMultiK}{110}
\newcommand{\RmMultiS}{17}

\newcommand{\RobComputeLow}{9}

\newcommand{\RobSeedsLow}{3}

\newcommand{\RobStoppingHigh}{10}
\newcommand{\RobStoppingLow}{20}
\newcommand{\RobStoppingUnclear}{25}
\newcommand{\RobTuningHigh}{15}
\newcommand{\RobTuningLow}{3}
\newcommand{\RobTuningUnclear}{37}
\newcommand{\RobVarLow}{8}
\newcommand{\ScopeEligHi}{910}
\newcommand{\ScopeEligLo}{510}
\newcommand{\ScopeEligSD}{190}
\newcommand{\ScopeNlabelled}{56}
\newcommand{\ScopeNpool}{1{,}889}
\newcommand{\ScopeNraw}{8{,}736}
\newcommand{\ScopeNterms}{18}

\newcommand{\ScopeNunique}{3{,}452}

\newcommand{\SensDiscrete}{0.25}

\newcommand{\SensFirst}{0.33}

\newcommand{\SensLowTune}{0.31}

\newcommand{\SensNoAnchor}{0.32}

\newcommand{\SensNoPre}{0.32}

\newcommand{\SensOnline}{0.63}

\newcommand{\ShareNeg}{13}

\newcommand{\StMulti}{0.35}
\newcommand{\StMultiHi}{0.45}
\newcommand{\StMultiK}{269}
\newcommand{\StMultiLo}{0.24}
\newcommand{\StMultiPiHi}{1.04}
\newcommand{\StMultiPiLo}{\ensuremath{-}0.35}
\newcommand{\StMultiS}{25}
\newcommand{\StOnline}{0.63}
\newcommand{\StOnlineHi}{0.89}
\newcommand{\StOnlineK}{204}
\newcommand{\StOnlineLo}{0.37}
\newcommand{\StOnlinePiHi}{1.91}
\newcommand{\StOnlinePiLo}{\ensuremath{-}0.65}
\newcommand{\StOnlineS}{14}
\newcommand{\StSingle}{0.18}
\newcommand{\StSingleHi}{0.26}
\newcommand{\StSingleK}{247}
\newcommand{\StSingleLo}{0.10}
\newcommand{\StSinglePiHi}{0.67}
\newcommand{\StSinglePiLo}{\ensuremath{-}0.31}
\newcommand{\StSingleS}{25}

\newcommand{\SuccFourDF}{4.0}
\newcommand{\SuccFourP}{0.320}

\newcommand{\SuccThreeDF}{5.4}
\newcommand{\SuccThreeP}{0.400}

\newcommand{\SuccTwoDF}{2.9}
\newcommand{\SuccTwoP}{0.009}
\newcommand{\TauB}{0.31}
\newcommand{\TauW}{0.33}
\newcommand{\TrDomN}{62}
\newcommand{\TrFour}{0.36}

\newcommand{\TrFourN}{95}
\newcommand{\TrFourS}{10}

\newcommand{\TrOne}{0.23}

\newcommand{\TrThree}{0.33}

\newcommand{\TrTwo}{0.30}

\newcommand{\TrajSeries}{145}

%% file: sections/abstract.tex
\begin{abstract}
Large language models are increasingly trained on their own outputs: a model samples solutions, a scoring rule selects among them, and the model is trained on the selection, often over several rounds. Studies of such loops report gains on their own models, benchmarks and numbers of rounds, so the size, variability and correlates of the change remain unknown. We present a systematic review and meta-analysis of weight-updating recursive self-improvement on verifiable mathematical and programming benchmarks. We define recursion as a composition of rounds and show, in an idealised model, that one round of filtering shifts the log odds of a correct answer by a constant, which yields reference shapes for trajectories across rounds. Each change is measured as a log odds ratio between the model before and after the loop on the same items, with an asymptotic variance derived under item-level pairing. From \ScopeNunique{} unique search records, a frame of \FrameN{} records whose abstracts name a verifiable benchmark was screened in duplicate ($\kappa = \KappaTwo$). Full-text extraction with a blind duplicate check yielded \NEffects{} outcome series from \NStudies{} studies. Multi-round loops raise the log odds of a correct answer by \StMulti{} (95\% CI \StMultiLo{} to \StMultiHi), single rounds by \StSingle{} and online reinforcement-learning loops by \StOnline, and every prediction interval includes losses. Only the type of loop survives correction for multiple testing, as an exploratory moderator. At equal round count single-round and multi-round loops do not differ, so the difference reflects additional rounds. On series reporting three rounds the increments shrink, consistent with recursion limited by the coverage of the base model, and the mean trajectory shows no acceleration. Few studies report compute-matched controls, so how much of the measured gain is new capability remains open.
\end{abstract}

%% file: sections/intro.tex
\section{Introduction}
\label{sec:intro}

The idea that a machine could improve the very procedure that produces it is older than machine learning itself. \citet{good1966speculations} argued that a machine able to design better machines would trigger a cascade of improvements whose end point lies beyond human design. For decades this remained a thought experiment. Large language models have turned a modest version of it into routine engineering practice. A model samples solutions, a scoring rule keeps the good ones, the model is trained on what it kept, and the cycle starts again. In game playing the pattern appeared as expert iteration \citep{anthony2017thinking}. It then reached language models through rationale bootstrapping \citep{zelikman2022star}, self-consistency pseudo-labels \citep{huang2023large} and reinforced self-training \citep{gulcehre2023reinforced,singh2023beyond}. Later variants let models reward themselves \citep{yuan2024selfrewarding}, play against earlier versions of themselves \citep{chen2024selfplay}, and learn by reinforcement on unlabelled test questions \citep{zuo2025ttrl} or on tasks they propose \citep{zhao2025absolute}. The topic is live because self-generated data now sits at the centre of post-training pipelines \citep{lambert2024tulu,guo2025deepseekr1}, while recursive training on generated data is also known to degrade models \citep{shumailov2024collapse}.

The literature does not say how much these loops help. Most studies report a gain, but each uses its own base model, its own benchmark, its own number of rounds and its own scoring rule. A reader cannot tell whether an improvement of five accuracy points on one benchmark is large or small relative to the rest of the field. Nor can the reader tell which design choices drive the variation between studies. Whether the gains keep growing with additional rounds or flatten after the first is equally open. Theoretical and empirical work makes sharp predictions on these points. One line of work ties the outcome of self-improvement to the gap between generating and verifying solutions \citep{song2025mind}. Another interprets it as a sharpening of probability mass the base model already assigns \citep{huang2025selfimprovement}. A third finds that reinforcement learning narrows the set of problems a model can solve at large sampling budgets \citep{yue2025does}. None of these predictions has been tested across the body of published loops.

This gap matters for three reasons. First, the compute devoted to self-generated data is now large, and practitioners choose verifiers, update rules and round counts without a cumulative estimate of what each choice is worth. Second, arguments about the trajectory of artificial intelligence often assume that self-improvement compounds; whether published loops compound or saturate is an empirical question with a measurable answer. Third, a single study measures one loop on one model, so it cannot separate the contribution of the loop from that of the base model, the benchmark or the evaluation protocol. Systematic review and meta-analysis, reported under standards such as PRISMA 2020 \citep{page2021prisma}, is the established method for synthesising many such studies in medicine and psychology. Machine learning has not applied it to this question.

We apply it here. We treat every published self-improvement loop as a study whose outcome is the change in accuracy of the model on a fixed set of test problems, measured before and after the loop. We place all such changes on a common scale that respects the ceiling of accuracy and combine them with a statistical model that accounts for the many results each paper reports. To read the pooled changes, we model one round of a loop as a reweighting of the model's own answers towards those a scoring rule accepts. The model shows on which scale successive rounds add, and it yields reference shapes for how the change can evolve over rounds. We then ask which features of the loop go with larger changes. The theory motivates the features we record, namely where the training signal comes from, whether human answers enter it, how data is carried across rounds, and how many rounds are run. Its quantitative predictions depend on quantities that published studies do not report, such as the precision of the scoring rule. The analysis therefore describes associations across the published record and leaves tests of the theory to controlled experiments.

The article makes five contributions. First, it defines weight-updating recursive self-improvement as a composition of rounds and shows, in an idealised model, that one round of filtering shifts the log odds of a correct answer by a constant, which yields three reference shapes for trajectories. It also gives a taxonomy of the design variables of a loop, released as a machine-readable extraction codebook. Second, it documents a reproducible search over arXiv and Semantic Scholar with dual independent screening and reports the agreement between screeners. Third, it provides the first pooled estimates of the before-and-after change produced by self-improvement loops on verifiable mathematical and programming benchmarks, separately for single-round, multi-round and online loops, together with their heterogeneity. Fourth, it relates the change to the recorded design variables, compares loop types at equal numbers of rounds, and compares the trajectory of the change with the reference shapes of the model. It also documents that the quantities needed to test the theory are absent from the published reports. Fifth, it releases the search records, screening decisions, extracted data, effect sizes and analysis code so that every number in the paper can be regenerated.

The rest of the article is organised as follows. Section~\ref{sec:background} reviews the families of self-improvement loops and the theory that predicts their behaviour. Section~\ref{sec:rsi} defines recursive self-improvement as an iterated map and derives what one round does to accuracy. Section~\ref{sec:formulation} defines the effect measure and derives its sampling variance. Section~\ref{sec:methods} describes the review protocol and the statistical models. Section~\ref{sec:experiments} reports the search, the pooled effect, the moderator and trajectory analyses, and the robustness checks. Section~\ref{sec:discussion} relates the findings to the theory, and Section~\ref{sec:conclusion} concludes with limitations and future work.

%% file: sections/background.tex
\section{Background and Related Work}
\label{sec:background}

The introduction placed recursive self-improvement within a long tradition and stated what is not known about it. This section narrows the scope to the concrete families of loops that the meta-analysis covers. We first describe loops that filter the model's own samples with an external check, then loops whose signal comes from the model itself, then the theory that predicts when either kind should work. We close by delimiting the neighbouring literatures that the review excludes.

The oldest family filters samples with a check that does not depend on the model. Expert iteration alternates between a search procedure that produces strong moves and a network trained to imitate them \citep{anthony2017thinking}. The Self-Taught Reasoner applies the same alternation to language: the model writes rationales for questions with known answers, keeps those that reach the correct answer, and is fine-tuned on them before the next round \citep{zelikman2022star}. Reinforced self-training separates a growing step, which samples a dataset from the current policy, from an improving step, which trains on the samples that a reward function scores highly \citep{gulcehre2023reinforced}. Its expectation-maximisation variant restarts every round from the base checkpoint and uses binary correctness as the reward \citep{singh2023beyond}. Later work adds learned verifiers trained on the model's own correct and incorrect samples \citep{hosseini2024vstar} and replaces supervised fine-tuning with preference optimisation over correct and incorrect chains of reasoning \citep{pang2024iterative}, using direct preference optimisation \citep{rafailov2023direct}. In all of these loops the scoring rule is external to the policy. It is a search procedure over game outcomes in expert iteration, a separately trained reward model in reinforced self-training, and the gold answer of each training question in the reasoning loops. The data are self-generated, while the supervision comes from outside the model.

A second family removes the external scorer. Huang and coauthors sample many chains of reasoning per question and treat the majority answer as a pseudo-label \citep{huang2023large}, building on self-consistency decoding \citep{wang2022selfconsistency}. Self-rewarding language models score their own responses with a judging prompt and train on the resulting preferences, so that the policy and its judge improve together \citep{yuan2024selfrewarding}. Test-time reinforcement learning uses majority votes on unlabelled test questions as rewards \citep{zuo2025ttrl}, and Absolute Zero lets one model propose tasks, solve them and verify the solutions with a code executor \citep{zhao2025absolute}. Self-play fine-tuning occupies an intermediate position: it needs no scorer, but it trains the model to distinguish human-written responses from those of its previous iterate, so human data remain the target \citep{chen2024selfplay}. Policy-gradient methods such as proximal policy optimisation \citep{schulman2017proximal} and group relative policy optimisation \citep{shao2024deepseekmath} are the update rules of most loops in this family. Reinforcement learning with verifiable rewards, which trains on fixed human-labelled questions with an answer checker \citep{lambert2024tulu,guo2025deepseekr1}, borders both families.

Theoretical work offers three accounts of when such loops should work. \citet{song2025mind} formulate self-improvement as verification, filtering and distillation of the model's own outputs. They show that its outcome is largely governed by the generation-verification gap, the improvement in accuracy obtained by reweighting a model's samples with its own verification. With some verification methods, they find that the gap divided by the remaining headroom, one minus the accuracy of generation, grows monotonically with pre-training compute. \citet{huang2025selfimprovement} formalise self-improvement as sharpening, in which the model acts as its own verifier and post-training concentrates probability on the high-quality responses it can already generate. Coverage here means that the base model already assigns non-negligible probability to good responses. In their analysis the supervised variant attains the best worst-case rate when coverage holds, while the online reinforcement-learning variant can bypass the coverage requirement through exploration. \citet{sun2025theoretical} model the whole training trajectory of self-improvement through the gap between solver and verifier capabilities, which implies a capability limit that a fitted trajectory can estimate. \citet{yue2025does} report that reinforcement learning raises pass@1 while pass@$k$ at large $k$ falls below that of the base model, where pass@$k$ is the probability that at least one of $k$ samples is correct \citep{chen2021evaluating}. The literature on model collapse adds a fourth account. Training each generation only on the outputs of the previous one erodes the tails of the distribution \citep{shumailov2024collapse}, while accumulating real and synthetic data across generations avoids model collapse \citep{gerstgrasser2024model}. A last finding bears on how before-and-after gains should be read. On Qwen2.5-Math models, reinforcement learning with random rewards raises MATH-500 accuracy by 21.4 points, close to the 29.1 points obtained with correct rewards, because the update amplifies behaviours learned in pretraining. The same spurious rewards fail on other model families \citep{shao2025spurious}.

Three neighbouring literatures fall outside the review. Inference-time methods such as iterative self-refinement improve an answer within one episode and leave the weights untouched \citep{madaan2023selfrefine}. Systems that rewrite their own scaffolding or agent code modify programs around a frozen model and report outcomes on heterogeneous agentic benchmarks. Examples are the Self-Taught Optimizer \citep{zelikman2023selftaught}, automated design of agentic systems \citep{hu2025automated} and the Darwin G\"odel Machine \citep{zhang2026darwin}. Instruction-generation pipelines that fine-tune the model once on a synthetic dataset \citep{wang2023selfinstruct} lack a loop over the weights. The closest secondary work is the survey of \citet{chen2026recursive}, which classifies 1,250 arXiv papers by what the system improves and by how far the loop closes without human intervention. It orders scoring signals into a verification hierarchy from formal verifiers to intrinsic self-assessment and observes that demonstrated self-improvement tracks that hierarchy. The survey is taxonomic and pools no effect sizes. We are not aware of a quantitative synthesis of self-improvement loops or of the neighbouring literatures. The next section turns the informal families described here into a formal object and models what one of its rounds does to accuracy.

%% file: sections/rsi.tex
\section{Recursive Self-Improvement as an Iterated Map}
\label{sec:rsi}

Section~\ref{sec:background} described self-improvement loops through their families and examples. Pooling their results requires a definition sharp enough to decide which studies belong to the population. Interpreting the pooled quantities further requires a model of what one round of a loop does to the accuracy of a model. This section supplies both. We first define a round as a map on the parameters of a model and recursion as the composition of such maps, and we place the three kinds of loop found in the literature within that definition. We then show that, under idealised conditions, one round of filtering adds a constant to the log odds of a correct answer. We close by deriving from this result the shapes that the change produced by a loop can take across rounds, which Section~\ref{sec:experiments} compares with the published trajectories.

The difficulty in defining the population is that almost every post-training method trains a model on outputs it produced. A definition that admits all of them mixes standard reinforcement learning on human-labelled data with loops in which the model writes its own questions, labels and rewards. The term recursive adds a requirement that informal usage leaves implicit. The model that a round improves must also produce the training data of the next round, so that each round acts on the output of the previous one. A definition therefore has to fix who generates the data, who scores it, and from which parameters the next round starts.

The intuition behind the formal construction is simple. A round shows the model many of its own answers, keeps those that a scoring rule accepts, and moves the model towards what was kept. The model after the round resembles a filtered copy of the model before it. Repeating the round on the filtered model filters again. Whether the repetition compounds depends on three things: whether the next round samples from the updated model, how sharply the scoring rule separates correct from incorrect answers, and whether the model produces correct answers at all. Definition~\ref{def:loop} fixes the first point, and Proposition~\ref{prop:shift} below quantifies the other two.

\begin{definition}[Weight-updating self-improvement loop and recursion]
\label{def:loop}
Let $\pi_{\theta_0}$ be a language model with parameters $\theta_0$. A round maps parameters $\theta_{t-1}$ to $\theta_t$ as follows. A set of prompts $\mathcal{X}_t$ is drawn from a fixed human-written pool, from an unlabelled pool, or from $\pi_{\theta_{t-1}}$ itself. For every $x \in \mathcal{X}_t$ the model draws $K$ responses $y_{1},\dots,y_{K} \sim \pi_{\theta_{t-1}}(\cdot \mid x)$. A scoring rule $S_t$ assigns each pair $(x, y_k)$ a score, using a gold answer, an executor, a proof checker, a vote among the $K$ responses, or a judgement by a model that shares parameters with $\pi_{\theta_{t-1}}$. A dataset $\mathcal{D}_t$ is built from the scored pairs, either alone or together with $\mathcal{D}_1,\dots,\mathcal{D}_{t-1}$. An update rule $U$ maps an initial point $\vartheta_t \in \{\theta_0, \theta_{t-1}\}$ and $\mathcal{D}_t$ to $\theta_t$. No model other than $\pi_{\theta_{t-1}}$ and its own copies generates the responses. We write the round as $\theta_t = \Phi_t(\theta_{t-1})$, where $\Phi_t$ may also depend on $\theta_0$ and on earlier datasets. A self-improvement loop with $T \geq 1$ rounds then produces
\begin{equation}
\label{eq:compose}
\theta_T = \Phi_T \circ \Phi_{T-1} \circ \dots \circ \Phi_1(\theta_0).
\end{equation}
The loop is recursive when $T \geq 2$, so that the responses of every round after the first are generated by a model that the loop itself produced.
\end{definition}

\begin{figure}[t]
\centering
\includegraphics{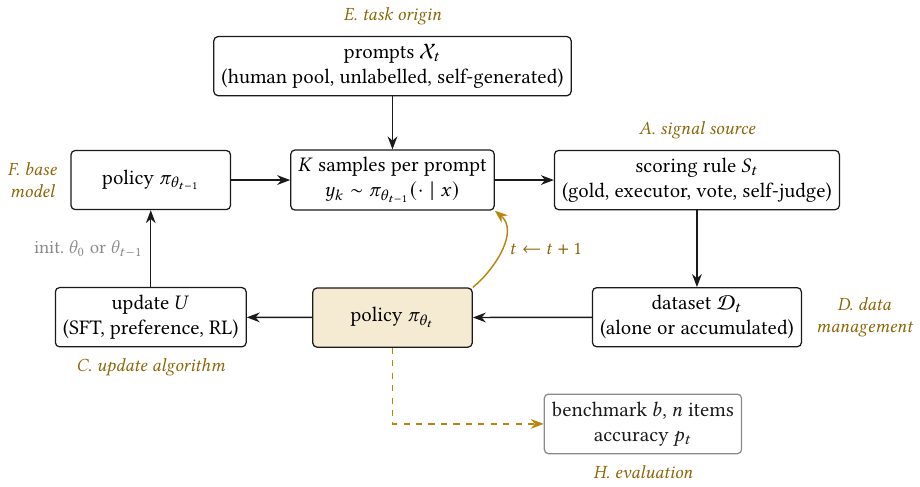}
\caption{One round $\Phi_t$ of a weight-updating self-improvement loop (Definition~\ref{def:loop}). Black boxes are the steps of the round; gold labels name the moderator families of the extraction codebook (Table~\ref{tab:codebook}, Appendix~\ref{app:codebook}) that each step defines. Families B, G, I and J describe the whole loop and are not attached to a single step. The gold arrow $t \leftarrow t+1$ is the recursion of~\eqref{eq:compose}. The dashed arrow is the measurement taken after a round on a fixed benchmark, which produces the accuracies $p_0, p_1, \dots, p_T$ compared by the effect measure of Section~\ref{sec:formulation}.}
\label{fig:loop}
\end{figure}

The definition admits any scoring rule and restricts the source of the responses to the model itself. It therefore admits rationale bootstrapping, reinforced self-training, majority-vote pseudo-labelling, self-rewarding and self-play, and it excludes distillation from a teacher. Recursion is a property of the source of the data. A loop that restarts every update from $\theta_0$, as the expectation-maximisation variant of reinforced self-training does \citep{singh2023beyond}, is recursive because the data of round $t$ come from $\pi_{\theta_{t-1}}$. Each clause of the definition is a design decision that the meta-analysis records as a moderator. The prompt source is the task origin and the scoring rule is the signal source. The choice between $\mathcal{D}_t$ alone and the union of past datasets is the data-management policy, the initial point $\vartheta_t$ is the restart policy, and $U$ itself is the update algorithm. Figure~\ref{fig:loop} draws one round together with these moderator families.

\begin{figure}[t]
\centering
\includegraphics{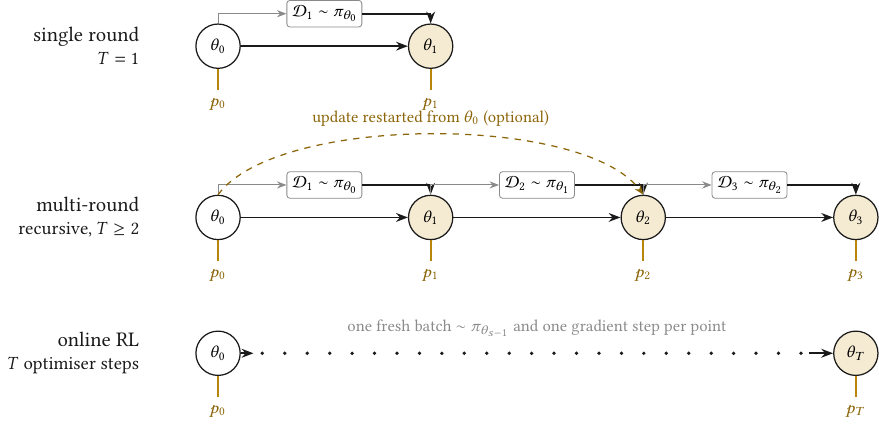}
\caption{The three kinds of loop admitted by Definition~\ref{def:loop}. White circles are the base model, gold circles models produced by the loop, grey boxes the self-generated datasets and grey arrows their generation, black arrows the updates, and gold ticks the accuracies reported on a benchmark. A multi-round loop may restart each update from $\theta_0$ (dashed arrow) and remains recursive, because its data come from the previous iterate. An online loop applies the same construction once per optimiser step and is usually evaluated only at its end.}
\label{fig:looptypes}
\end{figure}

The published loops instantiate the definition in three ways, drawn in Figure~\ref{fig:looptypes}. A single-round loop has $T = 1$. It fine-tunes the base model once on filtered samples of its own and is the first step of a recursion that the study does not continue. A multi-round loop has $T \geq 2$ discrete rounds and usually evaluates the model after each of them, so it exposes the trajectory $p_0, p_1, \dots, p_T$. An online reinforcement-learning loop fits the definition with $\Phi_t$ equal to one optimiser step on a fresh batch of responses. Its $T$ counts optimiser steps and runs into the hundreds, so it is recursive by construction. Such loops report accuracy at few checkpoints, usually only the last one. The review pools all three kinds and reports them separately.

The definition says what a loop is and leaves open what a round does to accuracy. A model of that effect serves two purposes in this article. It identifies the scale on which rounds combine, which Section~\ref{sec:formulation} adopts for the effect measure. It also yields reference shapes against which the published trajectories can be read. We obtain both from an idealised round. Fix a prompt $x$ and write $c_x(y) \in \{0,1\}$ for the correctness of a response $y$. The probability that the model answers $x$ correctly is then
\begin{equation}
\label{eq:px}
p(x) = \sum_{y} \pi(y \mid x)\, c_x(y).
\end{equation}
Assume that the scoring rule accepts a response with a probability that depends on the response only through its correctness, $a(x,y) = \alpha(x)$ when $c_x(y) = 1$ and $a(x,y) = \beta(x)$ when $c_x(y) = 0$. We call $\alpha/\beta$ the precision ratio of the scoring rule. It measures how much more readily the rule accepts a correct answer than an incorrect one, and it plays the role of the advantage of verification over generation that \citet{song2025mind} place at the centre of self-improvement. A gold-answer check has a large ratio, reduced only by correct final answers reached through wrong reasoning. A vote among the model's own samples has a ratio that depends on the model, as shown below.

The update moves the model towards the accepted responses. We represent this movement by the family
\begin{equation}
\label{eq:reweight}
\pi'(y \mid x) = \frac{\pi(y \mid x)\, a(x,y)^{\eta}}{Z(x)}, \qquad Z(x) = \sum_{y} \pi(y \mid x)\, a(x,y)^{\eta}, \qquad \eta \in (0,1].
\end{equation}
With $\eta = 1$ the updated model reproduces the distribution of the accepted samples, which is the limit of supervised fine-tuning on unlimited filtered data. With $\eta < 1$ the update moves only part of the way. Equation~\eqref{eq:reweight} is then the solution of the problem $\max_q \E_{y \sim q}[\log a(x,y)] - \eta^{-1}\,\mathrm{KL}(q \,\|\, \pi)$, the closed form of reward maximisation under a Kullback-Leibler penalty towards a reference model \citep{rafailov2023direct}, here with reward $\log a$ and reference $\pi$. The next result states what such a round does to $p(x)$.

\begin{proposition}[One round of filtering shifts the log odds by a constant]
\label{prop:shift}
Fix a prompt $x$, acceptance probabilities $\alpha(x), \beta(x) \in (0,1]$ and $\eta \in (0,1]$. Let $\pi'$ be given by~\eqref{eq:reweight}, and let $p$ and $p'$ be the probabilities~\eqref{eq:px} of a correct answer under $\pi$ and $\pi'$. Then the following hold.
First, if $0 < p(x) < 1$, then
\begin{equation}
\label{eq:shift}
\logit p'(x) = \logit p(x) + \eta \log \frac{\alpha(x)}{\beta(x)}.
\end{equation}
Second, $p(x) = 0$ implies $p'(x) = 0$, and $p(x) = 1$ implies $p'(x) = 1$. Third, for any two responses $y, y'$ with $c_x(y) = c_x(y')$ and $\pi(y' \mid x) > 0$, the ratio $\pi'(y \mid x)/\pi'(y' \mid x)$ equals $\pi(y \mid x)/\pi(y' \mid x)$.
\end{proposition}

\begin{proof}
Splitting the sum in $Z(x)$ by correctness gives $Z(x) = \alpha^{\eta} p + \beta^{\eta}(1-p)$, which is positive because $\alpha, \beta > 0$. Summing~\eqref{eq:reweight} over correct responses, on which $a = \alpha$, gives $p' = \alpha^{\eta} p / Z$, and summing over incorrect ones gives $1 - p' = \beta^{\eta} (1-p)/Z$. If $0 < p < 1$, both are positive and their ratio is
\begin{align*}
\frac{p'}{1-p'} = \Big(\frac{\alpha}{\beta}\Big)^{\eta} \frac{p}{1-p},
\end{align*}
whose logarithm is~\eqref{eq:shift}. If $p = 0$ the first expression gives $p' = 0$, and if $p = 1$ the second gives $1 - p' = 0$. Finally, two responses of the same correctness share the factor $a^{\eta}$ and the normaliser $Z$, which cancel in their ratio.
\end{proof}

The proposition has three consequences. First, a round of filtering adds the same amount $\eta \log(\alpha/\beta)$ to the log odds of a correct answer, whatever the starting accuracy. Log odds are therefore the scale on which rounds add, while on the accuracy scale the same round produces large gains near one half and small gains near the ceiling. Second, reweighting cannot place probability on correct answers that the model never produces. A prompt the model never solves stays unsolved, which is the coverage condition of \citet{huang2025selfimprovement} in its simplest form. Third, the round leaves the relative probabilities of the correct answers unchanged. It sharpens the model towards the correct answers it already produces and teaches no new ones. The same authors describe sharpening driven by the model's own scores of its outputs, and the round above is its analogue for a scoring rule of any origin. The idealisation ignores finite samples, limited capacity and generalisation across prompts. Benchmark items are mostly held out from training, so the shift that reaches them is modelled here only through $\eta$.

\begin{figure}[t]
\centering
\includegraphics{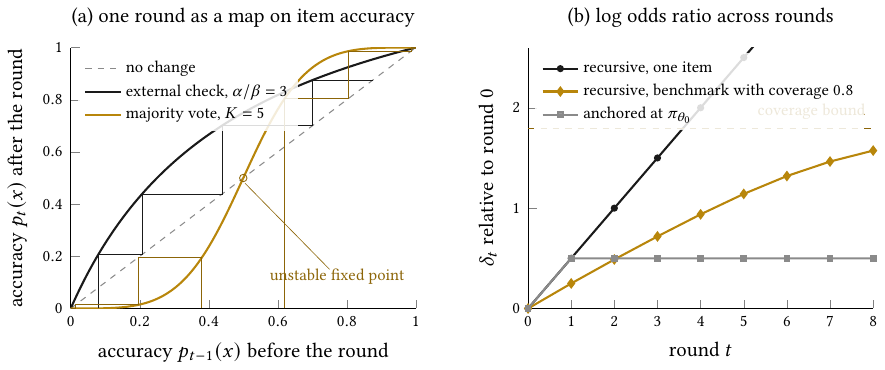}
\caption{The stylised model of Section~\ref{sec:rsi}. (a) Accuracy on one prompt after a round as a function of accuracy before it, for an external check with precision ratio $\alpha/\beta = 3$ (black) and a majority vote of $K = 5$ samples (gold), both with $\eta = 1$. Staircases iterate the maps: the external check raises any covered prompt towards one, while the vote drives prompts above one half to one and prompts below it to zero. (b) Log odds ratio relative to round 0 for one item gaining $c = 0.5$ per round (black), for a benchmark whose covered items (share $\kappa = 0.8$, starting logits $-2$, $0$ and $2$) gain the same amount (gold), and for a loop anchored at the base model (grey). The dashed line is the coverage bound $\logit \kappa - \logit P_0$. Parameters are illustrative.}
\label{fig:regimes}
\end{figure}

Applying the proposition round after round gives the shapes the change can take. Consider a recursive loop whose rounds share the precision ratio and the step $\eta$, and write $c = \eta \log(\alpha/\beta)$. Round $t$ applies Proposition~\ref{prop:shift} to $\pi_{\theta_{t-1}}$, so by induction on $t$ every prompt with $0 < p_0(x) < 1$ satisfies
\begin{equation}
\label{eq:compound}
\logit p_t(x) = \logit p_0(x) + t\, c, \qquad t = 0, 1, \dots, T.
\end{equation}
Three regimes follow, and Figure~\ref{fig:regimes}(b) draws them. In the anchored regime every update is regularised towards $\pi_{\theta_0}$ instead of the previous iterate, or every round samples from $\pi_{\theta_0}$. Each round then returns the same model $\pi_t \propto \pi_0\, a^{\eta}$, and the change stays at $c$ after the first round. In the compounding regime, \eqref{eq:compound} holds and the log odds of every covered prompt grow linearly without bound. In the coverage-limited regime the loop is recursive, but a share $1 - \kappa$ of the benchmark items is never solved by the base model. The benchmark accuracy $P_t$ is the average of $p_t(x)$ over items. By the second part of the proposition the uncovered items stay at zero, so $P_t \leq \kappa$ for every $t$. The benchmark-level change $\delta_t = \logit P_t - \logit P_0$ therefore increases with $t$ when $c > 0$ and is bounded by $\logit \kappa - \logit P_0$. It converges, and its increments tend to zero, although every covered item compounds linearly.

A self-derived signal changes the precision ratio itself. Consider majority voting in a simplification with one correct and one incorrect answer per prompt. A response is accepted when it agrees with the majority of $K$ further samples, with $K$ odd and the voters independent of the response. The vote is correct with probability $q_K(p) = \sum_{j > K/2} \binom{K}{j} p^{j} (1-p)^{K-j}$. A correct response is accepted with probability $\alpha = q_K(p)$ and an incorrect one with $\beta = 1 - q_K(p)$, so Proposition~\ref{prop:shift} gives
\begin{equation}
\label{eq:vote}
\logit p'(x) = \logit p(x) + \eta \logit q_K\big(p(x)\big).
\end{equation}
Since $q_K(p) > 1/2$ exactly when $p > 1/2$, the map has fixed points at $0$, $1/2$ and $1$, and the middle one repels. Prompts the model already answers correctly more often than not compound towards certainty. The others collapse towards zero, because the vote then certifies the wrong answer. With several distinct incorrect answers the vote follows the plurality and the threshold falls below one half. Figure~\ref{fig:regimes}(a) draws one round of an external check and of a vote as maps on the item accuracy. The staircases iterate each map from a few starting points.

These regimes are reference shapes for reading published trajectories. The quantities that would place a loop among them, $\alpha$, $\beta$, $\eta$ and $\kappa$, vary across loops, and none of the included studies reports them. Two shapes are nevertheless distinguishable in published trajectories: a constant increment per round, which is compounding, and no gain after the first round, which is anchoring. Coverage-limited recursion lies between them. Section~\ref{sec:exp-trajectory} compares the mean trajectory with both. The next section turns from what a round does to how its effect is measured on a benchmark and with what precision.

%% file: sections/formulation.tex
\section{The Effect Measure and Its Sampling Variance}
\label{sec:formulation}

Section~\ref{sec:rsi} defined the population of loops and showed that, in an idealised round, the log odds of a correct answer is the scale on which rounds add. Pooling requires an effect measure that is comparable across studies and a sampling variance for each effect. We first define the effect of a loop on a benchmark as a log odds ratio between accuracies on the same items. We then derive the sampling variance of that effect when both models answer the same items, and close with the consequences for the analysis.

The effect of a loop is a comparison between accuracies on the same benchmark. Let $p_t$ denote the proportion of the $n$ items of a benchmark that $\pi_{\theta_t}$ answers correctly, so that $p_0$ is the accuracy before the loop. The raw difference $p_t - p_0$ is not comparable across studies, because a gain of five points means more near the ceiling than in the middle of the scale. Log odds stretch the scale near its bounds, so that equal changes in log odds correspond to smaller changes in accuracy near 0 and 1. They give the standard effect measure for binary outcomes, and Proposition~\ref{prop:shift} shows that an idealised round of filtering adds a constant on this scale whatever the starting accuracy. Because heterogeneity depends on the scale, Section~\ref{sec:experiments} also reports the pooled change in accuracy points. The effect of round $t$ is
\begin{equation}
\label{eq:lor}
\delta_t = \logit p_t - \logit p_0, \qquad \logit p = \log \frac{p}{1-p}.
\end{equation}
A value $\delta_t = 0$ means no change, and $\exp(\delta_t)$ is the factor by which the odds of answering an item correctly are multiplied. For a base accuracy of $0.5$, an effect of $0.4$ moves accuracy to $0.60$; for a base accuracy of $0.8$, the same effect moves it to $0.86$. When a study reports an accuracy of exactly $0$ or $1$ we add one half to the number of correct items and one to the number of items before taking logits.

The precision of $\hat\delta_t$ depends on how the two accuracies co-vary. Both models answer the same $n$ items, so an easy item tends to be solved by both and a hard item by neither. Treating the two accuracies as independent ignores this pairing. The next result gives the variance under pairing and identifies the correlation that enters it.

\begin{proposition}[Sampling variance of the paired log odds ratio]
\label{prop:var}
Assume the $n$ items are an independent sample from a population of items. Let $A_i, B_i \in \{0,1\}$ indicate whether $\pi_{\theta_t}$ and $\pi_{\theta_0}$ answer item $i$ correctly, with $\Pr(A_i=1)=p_t$, $\Pr(B_i=1)=p_0$, $\Pr(A_i=B_i=1)=p_{11}$ and $0<p_t,p_0<1$. Let $\hat p_t$ and $\hat p_0$ be the sample proportions and $\hat\delta_t = \logit \hat p_t - \logit \hat p_0$. Then, as $n \to \infty$, $\sqrt{n}\,(\hat\delta_t - \delta_t)$ converges in distribution to $\mathcal{N}(0,\sigma^2)$ with
\begin{equation}
\label{eq:var}
\sigma^2 = \frac{1}{p_t(1-p_t)} + \frac{1}{p_0(1-p_0)} - \frac{2\varphi}{\sqrt{p_t(1-p_t)\,p_0(1-p_0)}},
\qquad
\varphi = \frac{p_{11} - p_t p_0}{\sqrt{p_t(1-p_t)\,p_0(1-p_0)}},
\end{equation}
where $\varphi$ is the phi coefficient between $A_i$ and $B_i$. Writing $v_t = 1/\{n p_t(1-p_t)\}$ and $v_0 = 1/\{n p_0(1-p_0)\}$, the asymptotic variance $\sigma^2/n$ equals $v_t + v_0 - 2\varphi\sqrt{v_t v_0}$.
\end{proposition}

\begin{proof}
The pairs $(A_i,B_i)$ are independent and identically distributed with mean $(p_t,p_0)$. By the multivariate central limit theorem, $\sqrt{n}\,(\hat p_t - p_t, \hat p_0 - p_0)$ converges to a centred Gaussian vector with covariance matrix
\begin{equation*}
\Sigma =
\begin{pmatrix}
p_t(1-p_t) & p_{11}-p_t p_0\\
p_{11}-p_t p_0 & p_0(1-p_0)
\end{pmatrix},
\end{equation*}
because $\Cov(A_i,B_i) = \E[A_iB_i] - \E[A_i]\E[B_i] = p_{11} - p_t p_0$. The map $g(a,b) = \logit a - \logit b$ is differentiable at $(p_t,p_0)$ with gradient $\nabla g = (1/\{p_t(1-p_t)\}, -1/\{p_0(1-p_0)\})$, since $\frac{d}{da}\logit a = 1/\{a(1-a)\}$. The delta method gives $\sqrt{n}\,(\hat\delta_t - \delta_t) \to \mathcal{N}(0, \nabla g^\top \Sigma \nabla g)$ in distribution. Expanding the quadratic form,
\begin{align*}
\nabla g^\top \Sigma \nabla g
&= \frac{p_t(1-p_t)}{p_t^2(1-p_t)^2} + \frac{p_0(1-p_0)}{p_0^2(1-p_0)^2} - \frac{2(p_{11}-p_tp_0)}{p_t(1-p_t)\,p_0(1-p_0)}\\
&= \frac{1}{p_t(1-p_t)} + \frac{1}{p_0(1-p_0)} - \frac{2\varphi}{\sqrt{p_t(1-p_t)\,p_0(1-p_0)}},
\end{align*}
where the second line substitutes $p_{11}-p_tp_0 = \varphi\sqrt{p_t(1-p_t)p_0(1-p_0)}$ from the definition of $\varphi$. Dividing by $n$ and using $\sqrt{v_tv_0} = 1/\{n\sqrt{p_t(1-p_t)p_0(1-p_0)}\}$ yields the second expression.
\end{proof}

The proposition describes a limiting distribution. For finite $n$ the estimator $\hat\delta_t$ has no finite variance, because $\hat p_t$ equals 0 or 1 with positive probability, which is why the continuity correction above is applied. The proposition has a direct practical consequence. Published studies report $p_0$ and $p_t$ but almost never the item-level agreement $p_{11}$, so $\varphi$ is unknown. A model obtained by training $\pi_{\theta_0}$ solves largely the same items as its parent, which makes $\varphi$ positive. Any non-negative $\varphi$ yields a variance no larger than $v_t + v_0$, so setting $\varphi = 0$ overstates the sampling variance of every effect. The primary analysis uses $v_t + v_0$, and a sensitivity analysis repeats it with $\varphi \in \{0.5, 0.8\}$. The inflated variances change the weights little, because under restricted maximum likelihood a larger sampling variance is partly offset by a smaller estimated heterogeneity, and the confidence intervals rest on cluster-robust standard errors in any case. Two further remarks delimit the result. Some studies report the mean accuracy over several samples per item, and some report pass@$k$ for $k > 1$ computed with the unbiased estimator of \citet{chen2021evaluating}. In both cases the per-item score lies in $[0,1]$ with variance at most $p(1-p)$ over the sampling of items, so the binomial formula remains conservative. The delta method is poor when accuracy is close to zero on small benchmarks, a case that a sensitivity analysis removes. The variance in~\eqref{eq:var} counts only the sampling of items; variation across training seeds is reported by few studies, so it enters the analysis of Section~\ref{sec:methods} as part of the between-series heterogeneity. That section describes how studies were found, how the accuracies were extracted, and how the effects $\hat\delta_t$ are pooled.

%% file: sections/methods.tex
\section{Review Protocol and Statistical Model}
\label{sec:methods}

Sections~\ref{sec:rsi} and~\ref{sec:formulation} fixed the population of loops and the effect $\delta_t$ that each loop produces on a benchmark. This section turns those definitions into a reproducible review that follows the PRISMA 2020 reporting guideline \citep{page2021prisma} and the protocol items of PRISMA-P \citep{moher2015prismap}. We first state the eligibility criteria and the search, then the selection and extraction procedures, and then the statistical model, its moderators, the trajectory analysis and the robustness checks.

A study was eligible if it trained a text-only large language model with a loop satisfying Definition~\ref{def:loop}. Online reinforcement learning was eligible only when the model itself generates at least one of the reward, the labels or the tasks, as in label-free reinforcement learning, self-play and self-rewarding. Plain reinforcement learning with verifiable rewards on a fixed human-labelled dataset was excluded unless it was organised in discrete generate-filter-train rounds, because it has its own large literature and would swamp the population. An eligible study also had to report the accuracy of the same model before and after the loop under the same evaluation protocol, on at least one verifiable mathematical or programming benchmark. Verifiable benchmarks are those whose answers are checked by exact match, by executing unit tests or by a proof checker, such as GSM8K \citep{cobbe2021training}, MATH \citep{hendrycks2021measuring} and HumanEval \citep{chen2021evaluating}. Studies were excluded if the training data came mainly from a stronger teacher or if the method acted only at inference time. They were also excluded if only scaffolds, prompts or agent code were modified, if the trained model was multimodal, or if only a reward model or verifier was improved. Surveys, position papers and purely theoretical work were excluded. Restricting this first data freeze to verifiable benchmarks keeps the outcome objective, and it leaves benchmarks scored by a language-model judge \citep{zheng2023judging,dubois2024length} to a later freeze.

The search queried the arXiv API and the Semantic Scholar bulk-search API for records submitted between 1 January 2022 and 8 December 2026. Each of \ScopeNterms{} self-improvement terms, such as self-improvement, self-training, self-play, self-rewarding, expert iteration and model collapse, was combined with a block of language-model terms; Appendix~\ref{app:search} lists the exact strings. The two sources returned \ScopeNraw{} records, which reduced to \ScopeNunique{} after removing duplicates by arXiv identifier, DOI and normalised title. A rule-based filter on titles and abstracts kept the \ScopeNpool{} records that mention a language model, a self-generated signal and a weight update. A data freeze is a fixed snapshot of search, screening and extraction to which every number of the article refers; later freezes extend the frame without altering earlier ones. The protocol was not registered before the search, and the frame, the screening and a provisional analysis were all produced on 8 December 2026. The sampling frame of this first freeze consists of the \FrameNdb{} records of that pool whose title or abstract names a verifiable benchmark. It is completed by \FrameNseed{} anchor studies, canonical loops of the field added by hand before screening because their abstracts name no benchmark (six) or because the keyword search missed them (one); a sensitivity analysis removes them. The recall of the rule-based filter on a list of canonical studies is reported in Section~\ref{sec:experiments}. Its precision was estimated on a stratified random sample of \ScopeNlabelled{} records labelled against the eligibility criteria by a language-model agent acting as research assistant. Records whose eligibility the labeller could not decide from title and abstract were labelled borderline.

Selection proceeded in two stages. At the title and abstract stage, two screeners decided independently on every record of the frame, with the options include, exclude and unclear. Both screeners were separate instances of the language model Claude Opus 5.5 with the default sampling configuration. Each was given only the written eligibility criteria and the records, with no access to the other's decisions, and the second screener processed the records in reverse order. Two instances of one model share systematic tendencies, so their agreement bounds random error and leaves shared bias unmeasured. Agreement was measured by Cohen's kappa \citep{cohen1960coefficient} and interpreted on the scale of \citet{landis1977measurement}. A record advanced to full text unless both screeners excluded it, which is the conservative rule for dual screening. At the full-text stage the extractor of each record decided eligibility against the same criteria, adding the reason insufficient data when no before-and-after accuracy was reported in a table or in the text. Full-text exclusions were decided by a single extractor and were adjudicated by reading the stated reason; they were not extracted a second time.

Data were extracted with a codebook of \CodebookNvars{} variables grouped into \CodebookNgroups{} families, reproduced in Table~\ref{tab:codebook} of Appendix~\ref{app:codebook}. The families follow Figure~\ref{fig:loop}: signal source, updated weights, update algorithm, data management across rounds, task origin, base model, loop budget, evaluation design, diversity control, risk of bias and the outcome itself. Extraction was carried out by further independent instances of the same language model working from the full text. The rules forbid any value not printed in a table or in the text and require, for each number, a locator such as a table row and column. An arm is one loop configuration applied to one base model, and the principal arm of a study is the first proposed arm recorded in its extraction. Extractors kept the proposed loop for each base model, up to three ablations that change one design choice, and re-implemented self-improvement baselines, with at most six arms per study. Control arms without a self-improvement structure, including compute-matched controls, were not extracted. Every extraction file was checked by a schema validator that rejects unknown variables, out-of-range values and series without a pre-loop measurement. Five adjudication rules were then applied uniformly. The first nullified the release month of every base model, because one extractor filled it from memory (\AdjROne{} arms). The second and third dropped outcomes that are not proportions of items solved (\AdjRTwo{} rows) and outcomes measured inside multi-agent evaluation protocols (\AdjRThree{} rows). The fourth replaced placeholder round counts by missing values (\AdjRFour{} arms), and the fifth dropped series left without a pre-loop or post-loop value (\AdjRFive{} cases). A random subsample of \DualNstudies{} included studies was extracted a second time by an extractor blind to the first, and the agreement between the two extractions is reported in Section~\ref{sec:experiments}. The risk-of-bias items record whether a study ran at least three seeds, reported their dispersion, reported a compute-matched baseline, tuned on a split disjoint from the test set, fixed the number of rounds in advance and avoided language-model judges.

Each extracted series is one base model, one loop configuration, one benchmark, one metric and one decoding rule, observed at rounds $0,1,\dots,T$. The primary effect of a series is $\hat\delta_T$, the log odds ratio between its last reported round and round $0$, with sampling variance $v_i = v_T + v_0$ from Proposition~\ref{prop:var}. Studies contribute several series, which share a research team, a code base and often a base model. Treating such effects as independent would understate the uncertainty, so we model them with three levels \citep{cheung2014modeling}. For effect $j$ of study $i$,
\begin{equation}
\label{eq:model}
\hat\delta_{ij} = \mu + u_i + w_{ij} + \varepsilon_{ij}, \qquad
u_i \sim \mathcal{N}(0,\tau_{\mathrm{b}}^2), \quad
w_{ij} \sim \mathcal{N}(0,\tau_{\mathrm{w}}^2), \quad
\varepsilon_{ij} \sim \mathcal{N}(0,v_{ij}),
\end{equation}
where $\mu$ is the average effect, $\tau_{\mathrm{b}}^2$ is the variance of true effects between studies, $\tau_{\mathrm{w}}^2$ is the variance between series of the same study, and $v_{ij}$ is the known sampling variance. The variance components are estimated by restricted maximum likelihood. The model-based standard error of $\hat\mu$ assumes that~\eqref{eq:model} is correctly specified, which is doubtful when series of a study share items and seeds. We therefore report cluster-robust standard errors with the CR2 small-sample correction and Satterthwaite degrees of freedom, clustered by study \citep{hedges2010robust,tipton2015small,pustejovsky2018small}. The share of total variance attributable to each level is summarised by the multilevel generalisation of $I^2$ \citep{higgins2002quantifying,cheung2014modeling}, and the spread of true effects by a 95\% prediction interval for the effect of a new series.

The moderator analysis replaces $\mu$ in~\eqref{eq:model} by $x_{ij}^\top\beta$, where $x_{ij}$ encodes the design of the loop. The first moderator is the class of the signal source, which contrasts external checks against gold answers, executors or proof checkers with signals produced by the model itself through votes, self-judgement or self-play. The design moderators are the use of human labels, the update algorithm, the data-management policy, the restart policy, the task origin, the use of negative samples and the type of loop, which distinguishes single-round, multi-round and online loops. The remaining moderators describe the setting. They are the domain, the evaluation on the training distribution, the unit of iteration, the logarithm of the parameter count, the logit of the base accuracy, the post-training stage of the base model and the role of the arm. The moderators above other than the type of loop, fourteen in all, were fixed before extraction and form the confirmatory family. The type of loop was added after a provisional analysis. The Qwen model family, high risk of test-set tuning, high risk from the stopping rule and the anchor status of a study were added after an internal review. These five moderators are exploratory. Each moderator is first entered alone. Levels represented by a single study are dropped, because a cluster-robust test cannot separate them from a study effect. A joint model enters the signal class, the use of human labels, the base accuracy, the model size and the domain together. The eligibility rule for online loops makes self-derived signals dominate the online stratum, so the signal source is also compared within discrete loops and within online loops. The multi-round level of the type of loop is defined by a reported round $t \geq 2$, so its contrast with single rounds compares a later round with the first. A second exploratory contrast therefore compares the two discrete types at round one, on the multi-round series that report it. Every test of a moderator is a cluster-robust Wald test with the CR2 correction, and the \NModTested{} moderator tests are corrected together by the Holm step-down procedure. The joint tests use the approximate Hotelling test of \citet{tipton2015jebs}. Single-coefficient tests with fewer than four degrees of freedom do not control the type I error rate reliably \citep{tipton2015small}, and we flag every test, single-coefficient or joint, whose denominator degrees of freedom fall below four.

The trajectory analysis asks how the effect evolves across rounds. It uses every round $t \geq 1$ of every series with discrete rounds and at least two reported rounds. Round indicators for $t = 1, 2, 3$ and $t \geq 4$ replace $\mu$, and random effects are placed on studies and on series. All rounds of a series share the round-0 estimate, so under Proposition~\ref{prop:var} with $\varphi = 0$ the sampling covariance between rounds $s \neq t$ of a series equals $v_0$, which fixes the off-diagonal blocks of the sampling covariance matrix. Successive rounds are compared with cluster-robust Wald tests. The round means of this model average partly different series, because studies report different numbers of rounds. An exploratory refit therefore restricts the model to series that report rounds one, two and three, so that every round mean is computed on the same series. Two descriptive quantities complement the model: the median increment $\hat\delta_t - \hat\delta_{t-1}$ between consecutively reported rounds, and the share of series whose best round is the last one reported.

Small-study effects were assessed with the funnel-asymmetry test \citep{egger1997bias,stanley2014meta}, which regresses the effect on its standard error. It adds $\sqrt{v_{ij}}$ as a moderator of~\eqref{eq:model}, and a positive slope indicates that less precise results report larger effects, a pattern associated with selective reporting. With dependent effects this test is valid when combined with cluster-robust errors \citep{rodgers2021evaluating}. The standard error of a log odds ratio is computed from the observed accuracies, so it depends on the effect itself, and this dependence alone can create an association. An exploratory version of the test therefore uses $1/\sqrt{n}$, which depends only on the number of benchmark items. The sensitivity analyses repeat the primary model with $\varphi \in \{0.5, 0.8\}$, without re-implemented baselines, without test-time loops trained on the evaluation questions, without pretrained base checkpoints and without anchor studies. They also restrict to studies with low or unclear risk of test-set tuning, use the first instead of the last reported round, change the scale to accuracy points, and leave out one study at a time. All models were fitted with metafor 5.2-1 \citep{viechtbauer2010metafor} and clubSandwich 0.7.1 in R. The analysis script was validated on simulated data with a known average effect before it was applied to the extracted data.

The protocol changed during the review, and the changes are reported here so that confirmatory and exploratory results can be told apart. During extraction, the parameter count and the number of rounds became optional fields, because proprietary models and some papers do not report them. The adjudication rules were written after reading the extractors' reports and before any effect was computed. After a provisional analysis of the first 48 extracted studies, the type-of-loop moderator and the floor, ceiling and table-only sensitivity analyses were added, and publication status was dropped as a moderator because the extractors had coded it partly from memory. An internal adversarial review of the first full draft led to further additions. They are the exploratory moderators, the Holm correction, the within-discrete comparison of signal sources, the stratified estimates by type of loop, the exact covariance of the trajectory model and the last five sensitivity analyses listed above. A second internal review led to the round-one comparison of loop types, the comparison of signal sources within online loops, the balanced trajectory model, the item-count version of the funnel-asymmetry test and a corrected matching rule for the duplicate extraction. All results that depend on these additions are exploratory. Section~\ref{sec:experiments} reports what the protocol produced.

%% file: sections/experiments.tex
\section{Experiments}
\label{sec:experiments}

Section~\ref{sec:methods} specified how studies were found, extracted and pooled. This section reports what that procedure produced, in the order in which the evidence was built. We first describe the search and the selection of studies, then measure how reliably the data were extracted, then estimate the before-and-after change overall and by type of loop. The last three subsections relate the variation between loops to their design, follow the change across rounds and compare it with the reference shapes of Section~\ref{sec:rsi}, and examine risk of bias and the sensitivity of the estimates.

\subsection{Search, Screening and Selection}
\label{sec:exp-search}

\begin{figure}[htbp]
\centering
\includegraphics{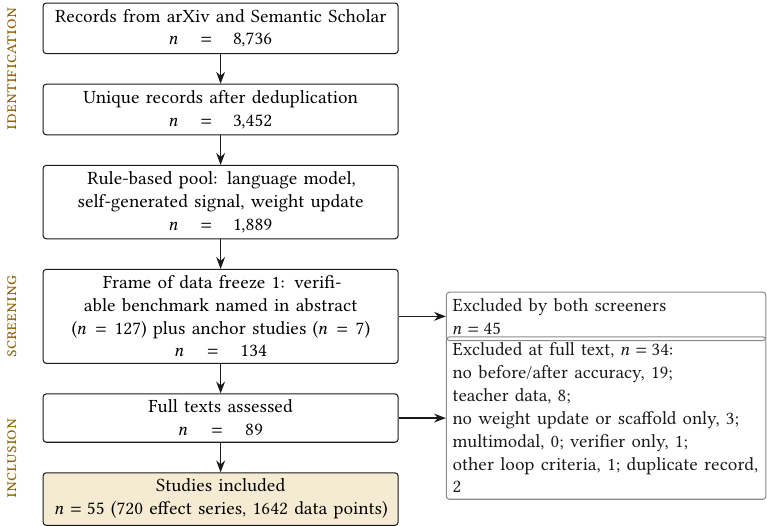}
\caption{Flow of records through the review, following PRISMA 2020. The frame of data freeze 1 is the subset of the rule-based pool whose abstract names a verifiable mathematical or programming benchmark, completed with anchor studies added by hand. Exclusion reasons at full text are those recorded by the extractors and adjudicated by the author.}
\label{fig:prisma}
\end{figure}

The search ran on 8 December 2026 and returned \ScopeNraw{} records, of which \ScopeNunique{} were unique. Two checks calibrate the rule-based filter that reduced them to the pool of \ScopeNpool{} candidates. For recall, we listed 25 canonical studies before looking at the results; 24 fall within the scope, and the database search retrieved 23 of them. The missing one, iterative reasoning preference optimisation \citep{pang2024iterative}, names a search term in its abstract but none of the language-model terms that every query required, so it entered the frame as an anchor study. For precision, the labelled stratified sample puts the number of eligible studies in the whole database between \ScopeEligLo{} and \ScopeEligHi{}, depending on how borderline records are counted, with a stratified standard error of about \ScopeEligSD{} for the lower figure. The frame of this data freeze, the records whose abstract names a verifiable benchmark, therefore covers a minority of the eligible literature. Restricting the frame in this way may favour studies that advertise a benchmark gain in their abstract, which would bias the pooled change upwards. The size of this bias is unknown until a later freeze extends the frame. Figure~\ref{fig:prisma} traces every record from identification to inclusion.

The two screeners agreed on \AgreeThree\% of the \FrameN{} records across the three options, with Cohen's $\kappa = \KappaThree$, which the scale of \citet{landis1977measurement} labels substantial. On the decision that matters for the next stage, exclusion against any other option, they agreed on \AgreeTwo\% of records with $\kappa = \KappaTwo$, at the lower edge of the band labelled almost perfect. Most disagreements involved the option unclear, which the rule of advancing any record not excluded by both screeners resolves conservatively. Of the \FulltextN{} full texts assessed, \FTIncluded{} were included and \FTExcluded{} excluded. The most frequent exclusion reason was the absence of a before-and-after accuracy measured by the same paper under the same protocol (\ExclData{} studies), typically because results appeared only in figures or because the pre-loop score was copied from another paper. Training data supplied by a stronger teacher excluded \ExclTeacher{} further studies. The included studies contribute \NEffects{} outcome series from \NArms{} arms and \NRows{} extracted data points, and \NStudiesRecent{} of the \NStudies{} studies appeared in 2025 or 2026.

\FloatBarrier
\subsection{Reliability of the Extraction}
\label{sec:exp-reliability}

Because extraction was carried out by language-model agents, its reliability had to be measured before pooling. A random subsample of \DualNstudies{} included studies was re-extracted by two new agents that had no access to the first extraction. The second extraction was consolidated with the same adjudication rules. Its series were matched to the first on base model, benchmark, metric, $k$, decoding rule and arm role. Arm identifiers are chosen freely by each extractor and cannot enter the match. When several arms of one extraction share all six attributes, as two ablations of the same model do, the combination does not identify a series and was left unmatched. Table~\ref{tab:agreement} reports the agreement, with Clopper-Pearson intervals \citep{clopper1934use} where the counts are small.

\begin{table}[htbp]
\centering
\small
\caption{Agreement between the primary extraction and the blind duplicate extraction of a random subsample of included studies. Series are matched on base model, benchmark, metric, $k$, decoding rule and arm role; combinations shared by several arms of one extraction are left unmatched. Bracketed values are Clopper-Pearson 95\% intervals.}
\label{tab:agreement}
\input{agreement_table}
\end{table}

The two extractions agreed on every eligibility decision. Where both contain an identifiable series, they recorded identical round-0 and last-round accuracies in \DualExactZero\% of the \DualMatched{} cases. The reading of numbers is therefore highly reproducible. The choice of what to extract is less so. The first extraction holds \DualSeriesOne{} series and the second \DualSeriesTwo, mostly because the second recorded additional metrics, and \DualAmbig{} attribute combinations were shared by several arms and could not be matched. The genuine disagreements lie among these unmatched combinations. In one study the extractors chose different halves of the GSM8K test set, and in another they kept different ablation arms under the cap of six arms per study. With eleven studies, the lower confidence bounds on categorical agreement lie near 70\%, and the restart policy was the least reliable variable. The full-text exclusions were not duplicated, so false exclusions remain unmeasured.

\FloatBarrier
\subsection{Before-and-After Change Produced by the Loops}
\label{sec:exp-pooled}

\begin{figure}[p]
\centering
\includegraphics{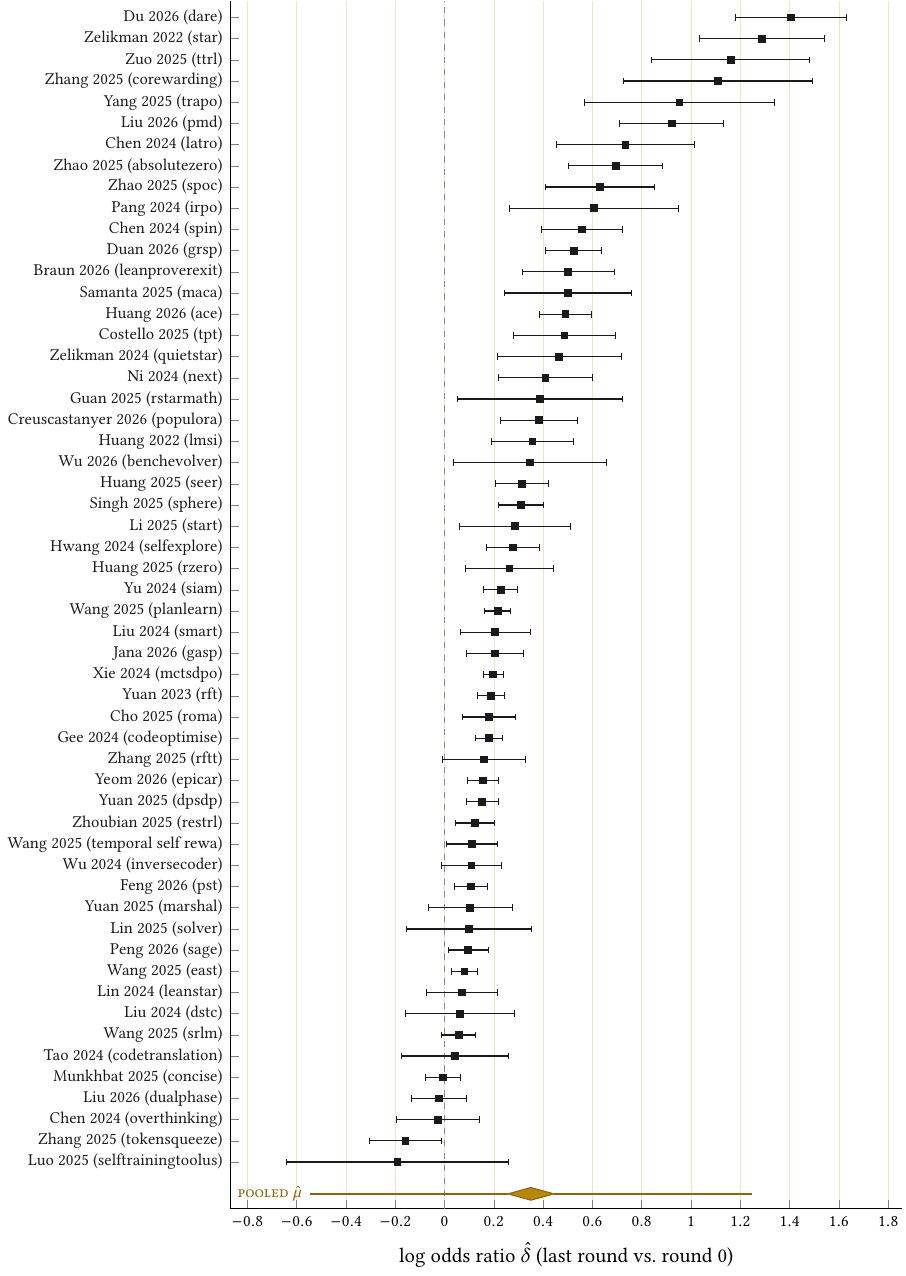}
\caption{Before-and-after change in the log odds of solving a benchmark item for each included study, comparing the last reported round with the model before the loop. Squares are study-level summaries across series, ordered by size, with 95\% confidence intervals that count item sampling only and are therefore too narrow. The diamond is the pooled estimate $\hat\mu$ with its cluster-robust 95\% confidence interval, and the horizontal line through it is the model-based 95\% prediction interval for a new series. Labels give the first author, year and the short name used in the data files.}
\label{fig:forest}
\end{figure}

The primary analysis fits the three-level model~\eqref{eq:model} to the last-round effect of each of the \NEffects{} series. Each effect compares the model after the loop with the same model before it. No study contributes a control arm, so the effect includes everything the loop adds to the model, from new capability to learned answer formats and extra training compute. Figure~\ref{fig:forest} shows the effect of every study, summarised across its series, together with the pooled estimate and its prediction interval.

Across all series the pooled log odds ratio is $\hat\mu = \MuHat$ with 95\% confidence interval $[\MuLo, \MuHi]$ (cluster-robust standard error \MuSE, \MuDF{} degrees of freedom). In odds, the loops multiply the odds of solving an item by \MuOR, with interval $[\MuORLo, \MuORHi]$. On the scale of accuracy points the pooled change is \RD{} points, with interval $[\RDLo, \RDHi]$. The median series gains \MedianGain{} points, with an interquartile range from \GainQone{} to \GainQthree{} points, and \ShareNeg\% of series end below their starting accuracy.

\begin{figure}[htbp]
\centering
\includegraphics{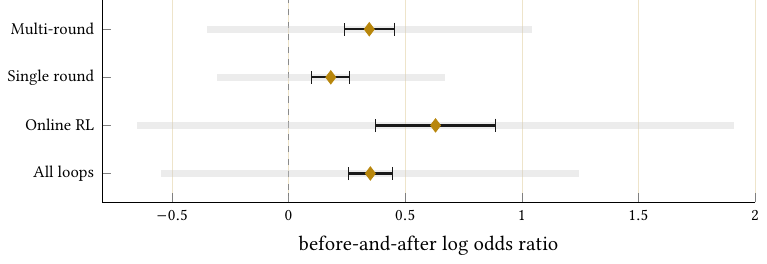}
\caption{Pooled before-and-after log odds ratio by type of loop. Gold diamonds are the estimates with their cluster-robust 95\% confidence intervals (black); the wide grey bands are the model-based 95\% prediction intervals for a new series of the same type. Every prediction interval crosses zero.}
\label{fig:strata}
\end{figure}

The overall mean averages three kinds of loop in proportions set by the eligibility rule, so the strata of Table~\ref{tab:strata} and Figure~\ref{fig:strata} are the estimands of interest. Multi-round loops change the log odds by \StMulti{} $[\StMultiLo, \StMultiHi]$ across \StMultiS{} studies. Single-round loops change it by \StSingle{} $[\StSingleLo, \StSingleHi]$, and online reinforcement-learning loops by \StOnline{} $[\StOnlineLo, \StOnlineHi]$ across \StOnlineS{} studies. \NStudiesMultiStratum{} studies contribute series to more than one stratum, so the strata are not independent samples, and the moderator contrasts of Section~\ref{sec:exp-moderators} test their differences.

\begin{table}[htbp]
\centering
\small
\caption{Pooled before-and-after log odds ratio by type of loop, from separate three-level models with cluster-robust CR2 95\% confidence intervals and model-based 95\% prediction intervals.}
\label{tab:strata}
\begin{tabular}{@{}lrrrrr@{}}
\toprule
Type of loop & $\hat\mu$ & 95\% CI & 95\% PI & series & studies\\
\midrule
Multi-round (discrete, $T \geq 2$) & \StMulti & [\StMultiLo, \StMultiHi] & [\StMultiPiLo, \StMultiPiHi] & \StMultiK & \StMultiS\\
Single round (discrete, $T = 1$) & \StSingle & [\StSingleLo, \StSingleHi] & [\StSinglePiLo, \StSinglePiHi] & \StSingleK & \StSingleS\\
Online reinforcement learning & \StOnline & [\StOnlineLo, \StOnlineHi] & [\StOnlinePiLo, \StOnlinePiHi] & \StOnlineK & \StOnlineS\\
All loops & \MuHat & [\MuLo, \MuHi] & [\PiLo, \PiHi] & \NEffects & \NStudies\\
\bottomrule
\end{tabular}
\end{table}

The online stratum is heterogeneous in its signal. Of its \OnK{} series, \OnSelfK{} from \OnSelfS{} studies use a signal that the model derives alone, through votes, self-judgement or self-play. Another \OnMixedK{} series from \OnMixedS{} studies combine a self-derived component with a check against gold answers. The remaining \OnExtK{} series from \OnExtS{} studies apply an external check, an executor or an environment reward, to tasks the model generated. Human answers enter the signal of \OnLabK{} online series from \OnLabS{} studies. Within the stratum, series with signals derived by the model alone show a change larger by \OnSelfVsOther{} $[\OnSelfVsOtherLo, \OnSelfVsOtherHi]$ than the others ($p = \OnSelfVsOtherP$, \OnSelfVsOtherDF{} degrees of freedom).

\begin{figure}[htbp]
\centering
\includegraphics{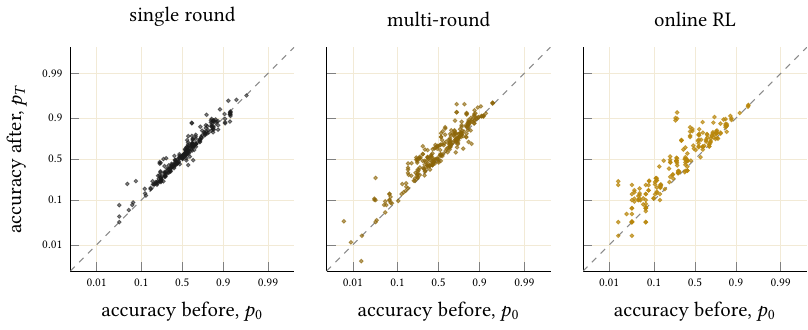}
\caption{Accuracy after the loop against accuracy before it for every series, by type of loop, with both axes on the logit scale and labelled in accuracy. Points above the dashed diagonal gained; the vertical distance to the diagonal is the log odds ratio $\hat\delta$. Accuracies of exactly 0 or 1 are plotted after the continuity correction of Section~\ref{sec:formulation}.}
\label{fig:labbe}
\end{figure}

The heterogeneity is large. In the overall model the standard deviation of true effects is \TauB{} between studies and \TauW{} between series of the same study, both comparable to the mean effect. The two random-effect levels account for \IsqTot\% of the total variance, \IsqB\% between studies and \IsqW\% within studies, and the within-study share also absorbs unreported variation across training seeds. The model-based 95\% prediction interval for a new series runs from \PiLo{} to \PiHi, and the interval of every stratum includes losses. Figure~\ref{fig:labbe} shows the same spread on the scale of the data. Each point places the accuracy of a series after the loop against its accuracy before it, both on the logit scale of the effect measure, so the vertical distance from the diagonal is $\hat\delta$. The next subsection asks which recorded features of the loops go with larger changes.

\FloatBarrier
\subsection{Moderators}
\label{sec:exp-moderators}

\begin{figure}[htbp]
\centering
\includegraphics{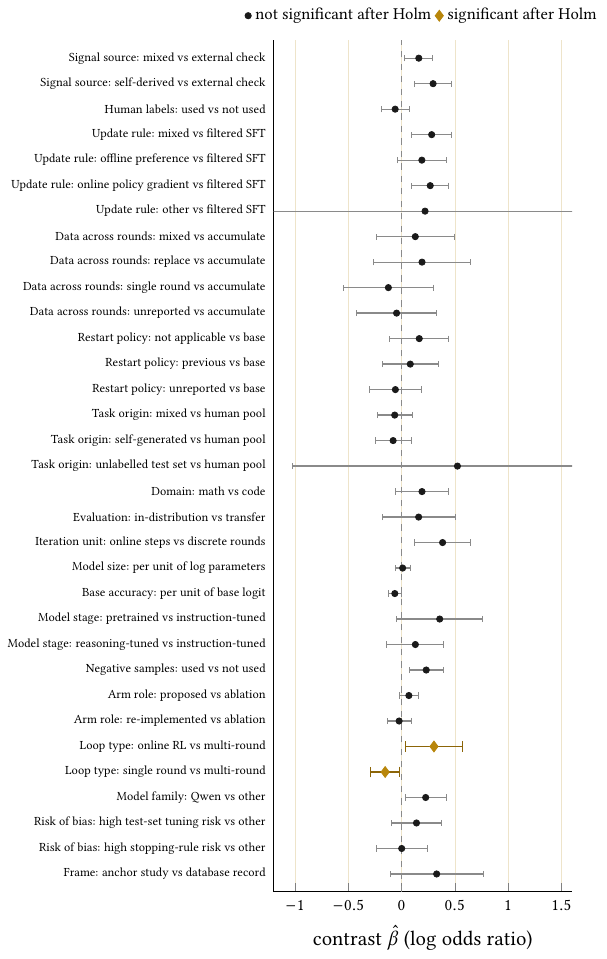}
\caption{Single-moderator meta-regressions of the last-round log odds ratio. Each row is a contrast from a separate three-level model with its cluster-robust CR2 95\% confidence interval; continuous moderators are slopes per unit. The gold contrasts belong to the only moderator whose Wald test survives the Holm correction. Intervals beyond the plotted range are clipped. Table~\ref{tab:moderators} gives the numbers.}
\label{fig:moderators}
\end{figure}

Each moderator was entered alone into the three-level model. Figure~\ref{fig:moderators} plots every contrast estimable with at least two studies per level, and Table~\ref{tab:moderators} in Appendix~\ref{app:moderators} gives the estimates, the Wald tests and the Holm correction over the \NModTested{} moderator tests.

\begin{figure}[htbp]
\centering
\includegraphics{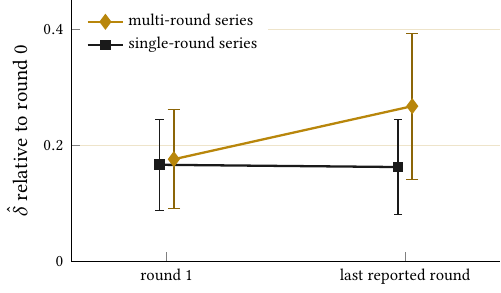}
\caption{Mean log odds ratio relative to round 0 of discrete series by type of loop, at round one and at the last reported round of the same series, from three-level models with cluster-robust 95\% confidence intervals. Multi-round series include only those that report round one. Single-round series have one round, so their two estimates differ only through the fit.}
\label{fig:roundmatched}
\end{figure}

Only the type of loop survives the multiplicity correction (Holm $p = \HolmLoop$), and it is an exploratory moderator added after a provisional analysis. Relative to multi-round loops, single-round loops show smaller changes, $\hat\beta = \ModSingle$ $[\ModSingleLo, \ModSingleHi]$, and online loops larger ones, $\hat\beta = \ModLoopOnline$ $[\ModLoopOnlineLo, \ModLoopOnlineHi]$. The single-round contrast compares the last reported round of multi-round series with the only round of single-round series. Figure~\ref{fig:roundmatched} compares the two types at equal round count. On round one, single-round series differ from the \RmMultiK{} multi-round series that report it, from \RmMultiS{} studies, by $\hat\beta = \RmDiff$ $[\RmDiffLo, \RmDiffHi]$ ($p = \RmDiffP$). On the last reported round of the same series the difference is \LrDiff{} $[\LrDiffLo, \LrDiffHi]$. The single-versus-multi contrast therefore measures the gain from additional rounds, together with the choice of the reported round, which Section~\ref{sec:exp-trajectory} follows directly. The online contrast is confounded with publication year, base model family and signal source.

Three further contrasts are nominally significant before correction. Loops with self-derived signals show larger changes than loops with external checks, $\hat\beta = \ModSelf$ $[\ModSelfLo, \ModSelfHi]$. Loops that train on rejected samples show larger changes than loops that discard them, $\hat\beta = \ModNeg$ $[\ModNegLo, \ModNegHi]$. Series on Qwen models show larger changes than series on other families, $\hat\beta = \ModQwen$ $[\ModQwenLo, \ModQwenHi]$. None of the three survives the correction.

The signal-source contrast in the full sample is partly a consequence of the eligibility rule. Online loops enter the review only when the model generates part of their reward, labels or tasks, so self-derived signals dominate the online stratum and the contrast mixes the source of the signal with the unit of iteration. Within discrete loops, where both kinds of signal occur, the difference shrinks to $\hat\beta = \DiscSelf$ with interval $[\DiscSelfLo, \DiscSelfHi]$ ($p = \DiscSelfP$). It is estimated from \DiscSelfS{} studies, of which only \DiscSelfSelfS{} use self-derived signals. The data are therefore compatible both with no difference between self-derived and external signals and with a difference as large as the overall mean. The Qwen contrast matters for a different reason. Reinforcement learning on Qwen models can raise accuracy even with random rewards \citep{shao2025spurious}, so part of the change measured on these models may come from amplified pretraining behaviours and answer formats.

The remaining design and setting moderators show no detectable association, for different reasons. Model size is weakly constrained. Over the observed range of 0.5 to 70 billion parameters, the slope of \ModSize{} per unit of log parameters, with interval $[\ModSizeLo, \ModSizeHi]$, allows total differences from about $-0.3$ to $+0.4$. Model size is also confounded with model family and publication year. Others are estimated with intervals that include zero and moderate differences. Self-generated tasks differ from human-written prompt pools by \ModSelfTask{} $[\ModSelfTaskLo, \ModSelfTaskHi]$, and mathematical benchmarks differ from programming benchmarks by \ModMath{} $[\ModMathLo, \ModMathHi]$. The slope on the base accuracy ($\hat\beta = \ModBase$, $p = \ModBaseP$) is not interpreted, because regressing a change on its own starting value couples the two through the sampling error of the starting value. Finally, the data-management and restart policies largely re-detect the type of loop. Every single-round loop is coded as single round for data management and as not applicable for restart. Tests with fewer than four denominator degrees of freedom, marked in Table~\ref{tab:moderators}, are not interpreted.

\begin{table}[htbp]
\centering
\small
\caption{Joint meta-regression of the last-round log odds ratio on five primary moderators, with cluster-robust CR2 95\% confidence intervals. Reference levels: external check, no human labels, programming domain.}
\label{tab:joint}
\input{joint_table}
\end{table}

Table~\ref{tab:joint} reports the joint model of the five primary moderators. It keeps the full-sample association of self-derived signals at $\hat\beta = \JointSelf$ $[\JointSelfLo, \JointSelfHi]$, but it cannot remove the association with the unit of iteration described above. The moderator analysis therefore yields no confirmatory finding. Its one Holm-surviving moderator is exploratory, and its discrete half reduces at equal round count to the gain from additional rounds. The other contrasts are hypotheses for controlled experiments.

\FloatBarrier
\subsection{Trajectory Across Rounds}
\label{sec:exp-trajectory}

\begin{figure}[htbp]
\centering
\includegraphics{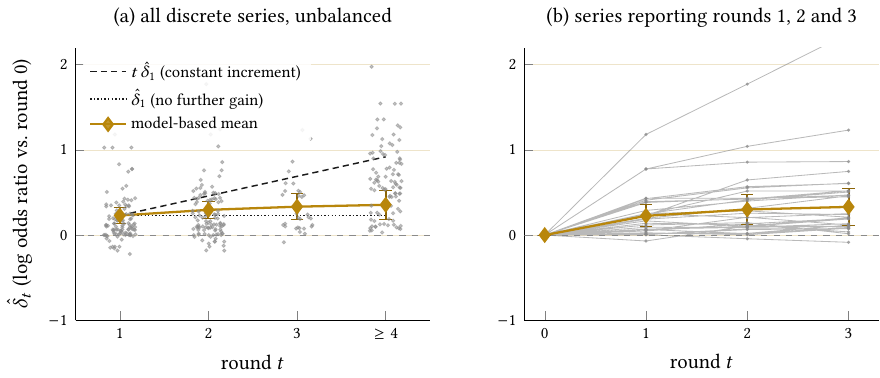}
\caption{Change produced by a self-improvement loop as a function of the number of rounds, for discrete loops. (a) All series reporting at least two rounds. Grey points are observed log odds ratios relative to round 0, jittered horizontally; gold diamonds are the model-based mean changes with cluster-robust 95\% confidence intervals; rounds four and beyond are pooled. The dashed and dotted lines are the compounding and anchored reference shapes of Section~\ref{sec:rsi}, drawn through the round-one mean. (b) The \BalSeries{} series from \BalStudies{} studies that report rounds one, two and three, with their individual trajectories in grey and the model-based means in gold.}
\label{fig:trajectory}
\end{figure}

The round-matched comparison locates the difference between loop types in the rounds after the first, so the change has to be followed round by round. Section~\ref{sec:rsi} supplies two reference shapes for this purpose: a constant increment per round, which is compounding, and no gain after the first round, which is anchoring. The trajectory analysis uses every round of the \TrajSeries{} discrete series that report at least two rounds. Table~\ref{tab:trajectory} and Figure~\ref{fig:trajectory}(a) report the model-based mean change at each round, with the number of studies behind each estimate and both reference shapes drawn from the round-one mean.

\begin{table}[htbp]
\centering
\small
\caption{Mean log odds ratio relative to round 0 at each round, for discrete series reporting at least two rounds, with cluster-robust CR2 95\% confidence intervals. The last column refits the model without the study that contributes most observations at round four and beyond.}
\label{tab:trajectory}
\input{trajectory_table}
\end{table}

The mean change rises from \TrOne{} after one round to \TrTwo{} after two, \TrThree{} after three and \TrFour{} after four or more. The step from the first to the second round has $p = \SuccTwoP$, but its test rests on \SuccTwoDF{} denominator degrees of freedom, below the threshold of four at which such tests become unreliable. The later steps have $p = \SuccThreeP$ and $p = \SuccFourP$, on \SuccThreeDF{} and \SuccFourDF{} degrees of freedom, because only \TrFourS{} studies report rounds beyond the third. Among series reporting consecutive rounds, the median increment is \IncOne{} at the first round and \IncTwo{} and \IncThree{} at the second and third. One study contributes \TrDomN{} of the \TrFourN{} observations at round four and beyond, and removing it leaves the trajectory essentially unchanged. In \PeakLast\% of series the best round is the last one reported, so most loops were still improving, or at least not degrading, when their authors stopped.

The round means average different series, because studies that stop early leave the later cells. If studies stop when gains stall, this composition change is itself informative. Figure~\ref{fig:trajectory}(b) removes it by restricting the model to the series that report rounds one to three. On this balanced panel the mean change is \BalOne{} after one round, \BalTwo{} after two and \BalThree{} after three. The two increments are \BalIncTwo{} ($p = \BalIncTwoP$) and \BalIncThree{} ($p = \BalIncThreeP$), both on about \BalIncTwoDF{} degrees of freedom. Constant increments would place round three at \BalLinThree, above the upper confidence limit of \BalThreeHi. Absence of further gain would place it at \BalOne, inside the interval. The published trajectories therefore show diminishing increments over the first three rounds, as coverage-limited recursion produces. The mean trajectory contains no evidence of acceleration, and the data cannot distinguish a plateau from continued slow growth.

\FloatBarrier
\subsection{Risk of Bias, Small-Study Effects and Sensitivity}
\label{sec:exp-sensitivity}

\begin{figure}[htbp]
\centering
\includegraphics{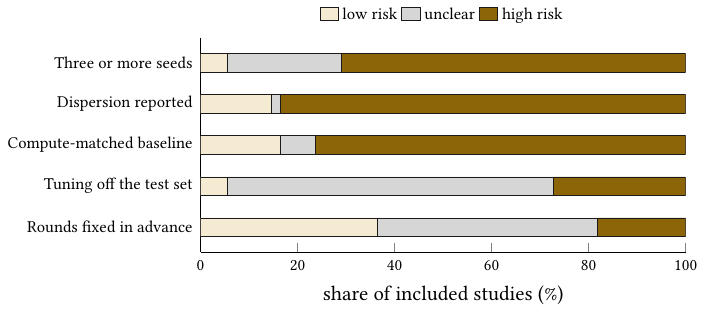}
\caption{Risk-of-bias items across the \NStudies{} included studies. Each bar splits the studies into low, unclear and high risk for one item. The item on language-model judges is omitted, because every benchmark of this freeze is scored without one.}
\label{fig:rob}
\end{figure}

The pooled estimates rest on studies with weak safeguards, so their robustness to study quality and to analytic choices has to be examined. Figure~\ref{fig:rob} summarises the risk-of-bias items. Only \RobSeedsLow{} of the \NStudies{} studies ran at least three seeds per configuration, and \RobVarLow{} reported any dispersion across runs. \RobComputeLow{} studies reported a baseline with the same sampling and training budget as the loop. A further study trained its baselines under the same setup but gave its own loop extra samples per question. The study-level item codes it as unclear, while the arm-level field counts it, which gives \NComputeMatchedArm{} studies with a compute-matched baseline. Hyperparameters or checkpoints were selected on the test benchmark in \RobTuningHigh{} studies and on a disjoint split in \RobTuningLow, and the remaining \RobTuningUnclear{} papers do not say. The number of rounds was fixed in advance in \RobStoppingLow{} studies, chosen with reference to test performance in \RobStoppingHigh, and left unclear in \RobStoppingUnclear. Overlap between generated data and the benchmark was tested in \ContamCheck{} studies, and pass@$k$ for some $k > 1$ was reported in \PassKLarge.

\begin{figure}[htbp]
\centering
\includegraphics{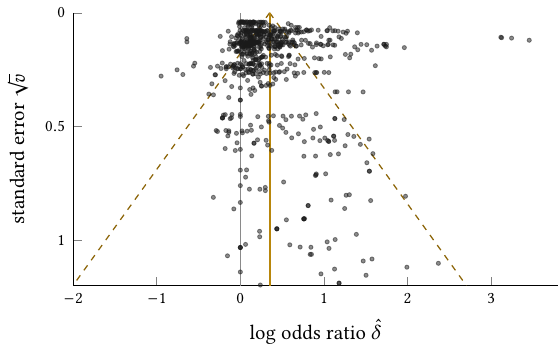}
\caption{Funnel plot of the last-round log odds ratios against their standard errors. The solid gold line marks the pooled estimate and the dashed lines its pseudo 95\% confidence limits; \FunnelOut{} series with standard errors above 1.2, all at accuracies near zero on 30-item or 40-item competition benchmarks, lie outside the plotted range.}
\label{fig:funnel}
\end{figure}

Figure~\ref{fig:funnel} plots each effect against its standard error, and Table~\ref{tab:sensitivity} repeats the primary analysis under every alternative of the protocol.

\begin{table}[htbp]
\centering
\small
\caption{Sensitivity of the pooled log odds ratio to the analytic choices of the protocol. Every row refits the three-level model with cluster-robust CR2 confidence intervals on the indicated subset or specification.}
\label{tab:sensitivity}
\input{sensitivity_table}
\end{table}

The funnel-asymmetry test finds no relation between effect and standard error, with slope \PetSlope{} and interval $[\PetSlopeLo, \PetSlopeHi]$. Its item-count version, which avoids the dependence of the standard error on the effect, gives a slope of \PetN{} on $1/\sqrt{n}$ with interval $[\PetNLo, \PetNHi]$. Both intervals are wide, and the test has limited power against selective reporting with dependent effects \citep{rodgers2021evaluating}. In this literature the standard error reflects the size of the benchmark more than the size of the study, and the selection that matters, the choice of round and checkpoint, does not act through precision. The risk-of-bias moderators are more informative. High risk of test-set tuning goes with a change larger by \ModTuning{} $[\ModTuningLo, \ModTuningHi]$, and a test-dependent stopping rule with a difference of \ModStopping; neither is distinguishable from zero.

The pooled estimate over all loops moves little under the alternatives of Table~\ref{tab:sensitivity} that keep every type of loop. Restricting to studies with low or unclear risk of test-set tuning gives \SensLowTune, and removing pretrained base checkpoints gives \SensNoPre. Removing the anchor studies gives \SensNoAnchor, and using the first instead of the last reported round gives \SensFirst. The within-item correlation $\varphi$ of Proposition~\ref{prop:var} leaves $\hat\mu$ unchanged at two decimals, and leaving out one study at a time keeps it between \LooLo{} and \LooHi. Restricting to one type of loop changes the estimate substantially, to \SensDiscrete{} for discrete loops and \SensOnline{} for online loops, which is why the strata are reported as separate estimands. Section~\ref{sec:discussion} relates these findings to the theory reviewed in Section~\ref{sec:background} and to the model of Section~\ref{sec:rsi}.

%% file: agreement_table.tex
\begin{tabular}{@{}lr@{}}
\toprule
Quantity & Value\\
\midrule
Studies re-extracted & 11\\
Eligibility decisions in agreement & 11 of 11 [72\%, 100\%]\\
Outcome series, first / second extraction & 105 / 137\\
Outcome series matched & 83\\
Key combinations shared by several arms (unmatched) & 64\\
Matched series with identical round-0 value & 100\%\\
Matched series with identical last-round value & 100\%\\
Correlation of $\hat\delta$ between extractions & 1.000\\
Matched series with $|\Delta\hat\delta| < 0.05$ & 100\%\\
Agreement on signal source (principal arm) & 100\% [72, 100]\\
Agreement on use of human labels (principal arm) & 100\% [72, 100]\\
Agreement on update algorithm (principal arm) & 100\% [72, 100]\\
Agreement on data across rounds (principal arm) & 100\% [72, 100]\\
Agreement on restart policy (principal arm) & 82\% [48, 98]\\
Agreement on task origin (principal arm) & 100\% [72, 100]\\
Agreement on unit of iteration (principal arm) & 100\% [72, 100]\\
\bottomrule
\end{tabular}

%% file: joint_table.tex
\begin{tabular}{@{}lrrrr@{}}
\toprule
Term & $\hat\beta$ & 95\% CI & df & $p$\\
\midrule
Intercept & 0.02 & [\ensuremath{-}0.24, 0.28] & 17.2 & 0.863\\
Signal source mixed vs external check & 0.16 & [0.03, 0.29] & 15.7 & 0.022\\
Signal source self-derived vs external check & 0.27 & [0.11, 0.43] & 12.2 & 0.003\\
Human labels used vs not used & 0.02 & [\ensuremath{-}0.09, 0.12] & 7.2 & 0.743\\
Base accuracy per unit of base logit & \ensuremath{-}0.04 & [\ensuremath{-}0.09, 0.00] & 26.9 & 0.067\\
Model size per unit of log parameters & 0.03 & [\ensuremath{-}0.04, 0.10] & 13.3 & 0.364\\
Domain math vs code & 0.20 & [\ensuremath{-}0.10, 0.50] & 8.6 & 0.167\\
\bottomrule
\end{tabular}

%% file: trajectory_table.tex
\begin{tabular}{@{}lrrrrr@{}}
\toprule
Round & series-rounds & studies & $\hat\delta_t$ & 95\% CI & without dominant study\\
\midrule
1 & 110 & 17 & 0.23 & [0.14, 0.32] & 0.22 [0.12, 0.31]\\
2 & 110 & 17 & 0.30 & [0.20, 0.40] & 0.28 [0.18, 0.39]\\
3 & 32 & 10 & 0.33 & [0.18, 0.49] & 0.32 [0.16, 0.48]\\
$\geq 4$ & 95 & 10 & 0.36 & [0.18, 0.53] & 0.34 [0.16, 0.52]\\
\bottomrule
\end{tabular}

%% file: sensitivity_table.tex
\begin{tabular}{@{}lrrr@{}}
\toprule
Analysis & $\hat\mu$ & 95\% CI & df\\
\midrule
Primary analysis ($\varphi = 0$) & 0.35 & [0.26, 0.44] & 53.0\\
Within-item correlation $\varphi = 0.5$ & 0.35 & [0.26, 0.44] & 53.0\\
Within-item correlation $\varphi = 0.8$ & 0.35 & [0.26, 0.44] & 53.0\\
Without re-implemented baselines & 0.36 & [0.26, 0.45] & 53.0\\
Without loops trained on test questions & 0.32 & [0.24, 0.40] & 49.3\\
Discrete-round loops only & 0.25 & [0.18, 0.32] & 38.5\\
Online reinforcement-learning loops only & 0.63 & [0.37, 0.89] & 12.8\\
Without accuracies below 0.02 or above 0.98 & 0.35 & [0.26, 0.44] & 52.9\\
Values read from tables only & 0.35 & [0.25, 0.45] & 50.1\\
Without pretrained base checkpoints & 0.32 & [0.22, 0.42] & 33.3\\
Without anchor studies & 0.32 & [0.23, 0.42] & 48.2\\
Low or unclear risk of test-set tuning only & 0.31 & [0.21, 0.41] & 38.6\\
First instead of last reported round & 0.33 & [0.24, 0.43] & 53.0\\
Leave one study out (range of $\hat\mu$) & \multicolumn{2}{c}{[0.33, 0.36]} & \\
\bottomrule
\end{tabular}

%% file: sections/discussion.tex
\section{Discussion}
\label{sec:discussion}

The experiments measured how much self-improvement loops change accuracy, how much that change varies, and which recorded features of a loop go with larger changes. They cannot by themselves say what these regularities mean for the mechanisms proposed in Section~\ref{sec:background}, because each theoretical prediction concerns a contrast that no included study was designed to test. This section reads the pooled evidence against those predictions and against the model of Section~\ref{sec:rsi}. We take the generation-verification gap and sharpening first, then the shape of the trajectory and model collapse, then the interpretation of before-and-after changes, and close with what the findings imply for how such experiments should be run and reported.

The generation-verification view of \citet{song2025mind} locates the potential of a loop in the advantage of verifying over generating, and the sharpening analysis of \citet{huang2025selfimprovement} predicts that online reinforcement learning can reach beyond what supervised self-improvement allows. The evidence bears on these predictions only weakly. In the model of Section~\ref{sec:rsi} the advantage of verification enters through the precision ratio $\alpha/\beta$ of the scoring rule. No included study reports it, and the codebook fields for verifier precision, acceptance rate and the generation-verification gap are empty for every series. The signal-source moderator is a coarse proxy for that ratio. Its full-sample association is largely inherited from the eligibility rule for online loops, and within discrete loops it is small and uncertain. Online loops do show the largest changes, in the direction of the sharpening prediction, but they also differ from discrete loops in publication year, base models and signal, so the comparison does not test the theory. The prediction of \citet{yue2025does} that reinforcement learning narrows the set of solvable problems cannot be assessed, because only \PassKLarge{} included studies report pass@$k$ for any $k > 1$. That these quantities are missing is itself a finding about reporting practice.

The trajectory answers part of the question about compounding raised in the introduction. On the series that report three rounds, the second round adds less than the first and the third less than the second. Constant increments, the compounding shape of Section~\ref{sec:rsi}, would place the third round above the confidence interval that the data give. Coverage-limited recursion produces this pattern: every item the base model can solve keeps gaining, while items it never solves cap the benchmark accuracy. The solver-verifier model of \citet{sun2025theoretical} predicts a similar approach to a capability limit. The data are also compatible with an anchored loop that gains little after its first round, and most reported trajectories end at their best round. The stylised vote of Section~\ref{sec:rsi} shows how a self-derived signal can drive items to zero accuracy, a mechanism distinct from the erosion of distribution tails that \citet{shumailov2024collapse} describe. Degradation does appear in the evidence: R-Zero shows, in its own analysis, accuracy declining for the largest model of its iteration analysis after the training step at which its main results are reported \citep{huang2025rzero}. The contrast between replacing and accumulating data across rounds \citep{gerstgrasser2024model} remains thin, because few included loops accumulate data.

The effects pooled here are before-and-after changes. They include whatever a loop teaches the model, including answer formats and the benefits of additional training compute. The larger changes on Qwen models, where random rewards can already raise accuracy \citep{shao2025spurious}, illustrate why a positive change is not evidence of new capability. Removing pretrained base checkpoints lowers the pooled estimate only slightly. Instruction-tuned models also learn benchmark answer formats, so this comparison does not bound the share of the change that format learning explains. The measurement that would separate the contribution of self-generated supervision from that of extra training is the comparison against a compute-matched control. \NComputeMatchedArm{} included studies report such a control, but the extraction rules of this freeze kept only loop arms, so the control arms were not recorded.

These findings carry a practical message for researchers who run such loops. The change produced by a single loop is modest on the raw scale, with a median of \MedianGain{} accuracy points, and its prediction interval includes losses. A claim that a new loop improves a model therefore needs the safeguards that the included studies mostly lack. The first two are several seeds with their dispersion and a baseline that spends the same compute on sampling and training without the self-improvement structure. The other two are a number of rounds fixed before seeing test results and the full trajectory, including the rounds after the peak. Reporting the acceptance rate and precision of the scoring rule, pass@$k$ at large $k$ and results on more than one model family would let future syntheses place loops within the regimes of Section~\ref{sec:rsi} and test the narrowing and amplification hypotheses. Section~\ref{sec:conclusion} summarises the article and states the limitations that bound these conclusions.

%% file: sections/conclusion.tex
\section{Conclusion}
\label{sec:conclusion}

This article carried out a systematic review and meta-analysis of weight-updating recursive self-improvement in large language models. It defined recursive self-improvement as a composition of rounds and showed, in an idealised model, that one round of filtering shifts the log odds of a correct answer by a constant set by the precision of the scoring rule. From this result it derived three reference shapes for the change across rounds: anchored, compounding and coverage-limited. It derived the asymptotic variance of the paired log odds ratio that measures the before-and-after change. It then searched arXiv and Semantic Scholar, screened the records in duplicate, and extracted \NEffects{} outcome series from \NStudies{} studies with a validated codebook and a blind duplicate extraction. The changes were pooled with a three-level model and cluster-robust inference.

On verifiable mathematical and programming benchmarks, multi-round loops raise the log odds of solving a problem by \StMulti{} on average, with 95\% confidence interval $[\StMultiLo, \StMultiHi]$. Single rounds raise it by \StSingle{} and online reinforcement-learning loops by \StOnline. Across all loops the pooled change is \RD{} accuracy points. The changes are highly heterogeneous, and the prediction interval of every type of loop includes losses. The type of loop is the only moderator that survives correction for multiple testing. It was added after a provisional analysis, and at equal round count single-round and multi-round loops do not differ, so its discrete part measures the gain from additional rounds. The association of self-derived signals with larger changes is largely an artefact of the eligibility rule and is uncertain within discrete loops. On series that report three rounds, the second round adds less than the first and the third less than the second. On these series, constant increments would place the third round above its confidence interval, and the mean trajectory shows no acceleration.

Taken together, the published record shows that self-improvement loops usually raise benchmark accuracy, that the first round contributes most of the measured gain, and that the mean trajectory shows no compounding returns. Its shape is consistent with recursion limited by the coverage of the base model and with loops that gain little after their first round. The record does not yet show how much of the gain is new capability, because the included studies rarely compare against controls that spend the same compute.

The conclusions are bounded in several ways. The frame of this first data freeze covers the studies whose abstract names a verifiable benchmark. They are a minority of the \ScopeEligLo{} to \ScopeEligHi{} eligible studies that the scoping estimate places in the database, and the restriction may favour studies that advertise a gain. Benchmarks scored by language-model judges are excluded. Screening, extraction and the precision sample were performed by language-model agents of a single model family. Their agreement was measured, but the full-text exclusions were not duplicated and no human audit has yet been carried out. The effects are uncontrolled before-and-after changes, and the moderators are observed features of studies whose associations with the effect are not causal. The protocol was not registered, and the results that depend on elements added after a provisional analysis or an internal review are exploratory. The variance of each effect counts only the sampling of benchmark items, because training seeds are rarely reported. The model of Section~\ref{sec:rsi} is an idealisation whose parameters no study reports.

Future work follows directly from these limits. The next data freeze will extend the extraction to all eligible studies and add benchmarks scored by judges, under an analysis plan registered before extraction. It will also extract the compute-matched control arms that some studies report, so that the effect of self-generated supervision can be separated from that of extra training. A human audit of a random sample of extracted values and of all full-text exclusions will calibrate the error of the agent pipeline. Released checkpoints would allow item-level reanalysis, which identifies the within-item correlation of Proposition~\ref{prop:var}, the coverage $\kappa$ and the precision ratio of the model of Section~\ref{sec:rsi}. Finally, the hypotheses left open here concern the roles of the signal source, the model family and the number of rounds. They call for controlled experiments that vary one design variable of the loop while holding the others fixed, and the review itself can be maintained as a living synthesis that later freezes update.

%% file: sections/appendix.tex
\section{Search Strings}
\label{app:search}

The queries of Table~\ref{tab:search} were issued programmatically through the arXiv API, one query per term so that the yield of each term is recorded. The scoping script, its raw downloads and its log are released with the article.

\input{search_table}

\section{Extraction Codebook}
\label{app:codebook}

Table~\ref{tab:codebook} lists every variable of the extraction codebook. The table is generated from the machine-readable file used by the extraction validator, so the two cannot differ.

{\small
\input{codebook_table}
}

\section{Moderator Estimates}
\label{app:moderators}

Table~\ref{tab:moderators} gives the numbers behind Figure~\ref{fig:moderators}, together with the joint Wald test of each moderator, its denominator degrees of freedom and its Holm-adjusted $p$-value.

\begin{table}[htbp]
\centering
\scriptsize
\caption{Single-moderator meta-regressions. Each row is a contrast from a separate three-level model of the last-round log odds ratio, relative to the reference level stated in the contrast, with cluster-robust CR2 95\% confidence intervals and Satterthwaite $p$-values. Wald $p$, its denominator degrees of freedom and its Holm-adjusted value refer to the joint test of the moderator and are printed on its first row. A dagger marks tests with fewer than four denominator degrees of freedom. Below this threshold single-coefficient tests do not control the type I error rate reliably \citep{tipton2015small}, and the same threshold is applied to the joint tests.}
\label{tab:moderators}
\input{moderator_table}
\end{table}

\section{Included Studies}
\label{app:included}

Table~\ref{tab:included} lists the studies that entered the analysis, with the main design variables of their principal arm.

{\small
\input{included_table}
}

%% file: search_table.tex
\begin{table}[ht]
\centering
\small
\caption{arXiv queries of the search. Each term $T$ was issued as \texttt{(ti:"$T$" OR abs:"$T$") AND (abs:"language model" OR abs:"language models" OR abs:"LLM" OR abs:"LLMs") AND submittedDate:[202201010000 TO 202612082359]}. The arXiv engine stems the three variants of self-improvement to the same token, so they return identical counts. Semantic Scholar was queried once with the disjunction of all terms conjoined with the same language-model block, restricted to Computer Science and the years 2022 to 2026, and returned 3,422 records.}
\label{tab:search}
\begin{tabular}{@{}lr@{}}
\toprule
Term & arXiv hits\\
\midrule
\texttt{recursive self-improvement} & 155 \\
\texttt{self-improvement} & 946 \\
\texttt{self-improving} & 946 \\
\texttt{self-improve} & 946 \\
\texttt{self-training} & 232 \\
\texttt{self-play} & 243 \\
\texttt{self-rewarding} & 66 \\
\texttt{self-taught} & 33 \\
\texttt{self-evolving} & 753 \\
\texttt{self-evolution} & 343 \\
\texttt{self-generated} & 426 \\
\texttt{self-consuming} & 4 \\
\texttt{model collapse} & 128 \\
\texttt{expert iteration} & 31 \\
\texttt{reinforced self-training} & 10 \\
\texttt{rejection sampling fine-tuning} & 23 \\
\texttt{iterative preference optimization} & 10 \\
\texttt{iterative DPO} & 19 \\
\bottomrule
\end{tabular}
\end{table}

%% file: codebook_table.tex
\begin{longtable}{@{}p{0.22\textwidth}p{0.05\textwidth}p{0.29\textwidth}p{0.35\textwidth}@{}}
\caption{Extraction codebook. Level: S study, L loop configuration, M base model, O outcome record. A dagger marks optional fields.}\label{tab:codebook}\\
\toprule Variable & Level & Type and values & Definition \\ \midrule \endfirsthead
\toprule Variable & Level & Type and values & Definition \\ \midrule \endhead
\bottomrule \endfoot
\multicolumn{4}{@{}l}{\emph{Identification}} \\
\texttt{study\_\allowbreak{}id} & S & str & First-author surname, year and short slug; unique per study. \\
\texttt{record\_\allowbreak{}locator} & S & str & DOI if one exists, otherwise arXiv identifier of the version extracted. \\
\texttt{publication\_\allowbreak{}status} & S & one of: \texttt{journal}, \texttt{conference}, \texttt{workshop}, \texttt{preprint} & Peer-review status of the extracted version at the search date. \\
\texttt{affiliation\_\allowbreak{}type} & S & one of: \texttt{academic}, \texttt{industry}, \texttt{mixed} & Affiliations of the author list. \\
\texttt{code\_\allowbreak{}released} & S & bool & A public repository reproduces the loop. \\
\texttt{arm\_\allowbreak{}id} & L & str & Identifier of one loop configuration within the study. \\
\texttt{arm\_\allowbreak{}role} & L & one of: \texttt{proposed}, \texttt{ablation}, \texttt{reimplemented\_\allowbreak{}baseline} & Role of the configuration in the source study. \\
\multicolumn{4}{@{}l}{\emph{A. Verification signal}} \\
\texttt{signal\_\allowbreak{}source} & L & one of: \texttt{answer\_\allowbreak{}match}, \texttt{execution\_\allowbreak{}tests}, \texttt{formal\_\allowbreak{}checker}, \texttt{self\_\allowbreak{}judge}, \texttt{majority\_\allowbreak{}vote}, \texttt{cotrained\_\allowbreak{}verifier}, \texttt{self\_\allowbreak{}play\_\allowbreak{}outcome}, \texttt{environment\_\allowbreak{}reward}, \texttt{mixed} & Mechanism that scores or filters the model's own outputs. \\
\texttt{uses\_\allowbreak{}human\_\allowbreak{}labels} & L & bool & Human ground-truth answers or tests enter the signal. \\
\texttt{verifier\_\allowbreak{}shares\_\allowbreak{}weights} & L & bool & Judge or verifier shares parameters with the policy. \\
\texttt{verifier\_\allowbreak{}precision}$^\dagger$ & L & float in $[0, 1]$ & Reported precision of the filter on held-out labelled outputs. \\
\texttt{gen\_\allowbreak{}ver\_\allowbreak{}gap}$^\dagger$ & L & float & Reported generation-verification gap of the base model. \\
\multicolumn{4}{@{}l}{\emph{B. Modified components}} \\
\texttt{updated\_\allowbreak{}weights} & L & any of: \texttt{policy}, \texttt{reward\_\allowbreak{}model}, \texttt{verifier}, \texttt{task\_\allowbreak{}proposer} & Parameter sets updated inside the loop. \\
\multicolumn{4}{@{}l}{\emph{C. Update algorithm}} \\
\texttt{update\_\allowbreak{}algorithm} & L & one of: \texttt{filtered\_\allowbreak{}sft}, \texttt{offline\_\allowbreak{}preference}, \texttt{online\_\allowbreak{}policy\_\allowbreak{}gradient}, \texttt{mixed}, \texttt{other} & Learning rule applied to the self-generated signal. \\
\texttt{uses\_\allowbreak{}negatives} & L & bool & Rejected or low-reward samples enter the loss. \\
\multicolumn{4}{@{}l}{\emph{D. Data management across rounds}} \\
\texttt{data\_\allowbreak{}across\_\allowbreak{}rounds} & L & one of: \texttt{replace}, \texttt{accumulate}, \texttt{mixed}, \texttt{single\_\allowbreak{}round}, \texttt{unreported} & Whether round t trains on round-t data only or on the union of rounds. \\
\texttt{init\_\allowbreak{}each\_\allowbreak{}round} & L & one of: \texttt{base}, \texttt{previous}, \texttt{not\_\allowbreak{}applicable}, \texttt{unreported} & Checkpoint from which each round starts. \\
\texttt{real\_\allowbreak{}data\_\allowbreak{}fraction}$^\dagger$ & L & float in $[0, 1]$ & Share of human-written training examples mixed into each round. \\
\multicolumn{4}{@{}l}{\emph{E. Task origin}} \\
\texttt{task\_\allowbreak{}origin} & L & one of: \texttt{fixed\_\allowbreak{}human\_\allowbreak{}set}, \texttt{self\_\allowbreak{}generated}, \texttt{mixed}, \texttt{unlabelled\_\allowbreak{}test\_\allowbreak{}set} & Provenance of the prompts on which the model generates. \\
\multicolumn{4}{@{}l}{\emph{F. Base model}} \\
\texttt{model\_\allowbreak{}name} & M & str & Exact checkpoint name of the base model. \\
\texttt{model\_\allowbreak{}family} & M & str & Model family (Llama, Qwen, Mistral, Gemma, other). \\
\texttt{params\_\allowbreak{}b}$^\dagger$ & M & float & Parameter count in billions (total parameters for mixtures of experts); null if undisclosed. \\
\texttt{model\_\allowbreak{}stage} & M & one of: \texttt{pretrained}, \texttt{instruction\_\allowbreak{}tuned}, \texttt{reasoning\_\allowbreak{}tuned} & Post-training stage of the checkpoint entering the loop. \\
\texttt{model\_\allowbreak{}release}$^\dagger$ & M & str & Release month of the checkpoint, YYYY-MM. \\
\multicolumn{4}{@{}l}{\emph{G. Loop budget and compute}} \\
\texttt{rounds\_\allowbreak{}unit} & L & one of: \texttt{discrete\_\allowbreak{}rounds}, \texttt{online\_\allowbreak{}steps} & Whether iterations are discrete generate-train rounds or optimizer steps. \\
\texttt{n\_\allowbreak{}rounds}$^\dagger$ & L & int & Number of rounds (or steps) run, as reported; null if unreported. \\
\texttt{samples\_\allowbreak{}per\_\allowbreak{}prompt}$^\dagger$ & L & int & Samples drawn per prompt per round. \\
\texttt{n\_\allowbreak{}prompts}$^\dagger$ & L & int & Prompts per round. \\
\texttt{acceptance\_\allowbreak{}rate}$^\dagger$ & L & float in $[0, 1]$ & Share of generated samples retained by the filter. \\
\texttt{generated\_\allowbreak{}tokens}$^\dagger$ & L & float & Total tokens generated over the loop. \\
\texttt{compute\_\allowbreak{}matched\_\allowbreak{}baseline} & L & bool & The study reports a baseline with equal sampling and training budget. \\
\texttt{temperature}$^\dagger$ & L & float & Sampling temperature during data generation. \\
\multicolumn{4}{@{}l}{\emph{H. Evaluation design}} \\
\texttt{benchmark} & O & str & Benchmark name and split (for example GSM8K test). \\
\texttt{domain} & O & one of: \texttt{math}, \texttt{formal\_\allowbreak{}math}, \texttt{code}, \texttt{general\_\allowbreak{}reasoning}, \texttt{instruction\_\allowbreak{}following}, \texttt{agentic}, \texttt{other} & Task domain of the benchmark. \\
\texttt{evaluator} & O & one of: \texttt{exact\_\allowbreak{}match}, \texttt{execution}, \texttt{formal\_\allowbreak{}checker}, \texttt{llm\_\allowbreak{}judge}, \texttt{human} & How correctness or preference is scored. \\
\texttt{judge\_\allowbreak{}same\_\allowbreak{}family}$^\dagger$ & O & bool & LLM judge belongs to the same family as the trained model. \\
\texttt{in\_\allowbreak{}distribution} & O & bool & Training prompts come from the benchmark's own training split or distribution. \\
\texttt{n\_\allowbreak{}items} & O & int & Number of evaluated items. \\
\texttt{metric} & O & one of: \texttt{accuracy}, \texttt{pass\_\allowbreak{}at\_\allowbreak{}k}, \texttt{win\_\allowbreak{}rate}, \texttt{lc\_\allowbreak{}win\_\allowbreak{}rate}, \texttt{other} & Reported metric. \\
\texttt{k}$^\dagger$ & O & int & k of pass@k; 1 for accuracy. \\
\texttt{decoding} & O & one of: \texttt{greedy}, \texttt{sampled}, \texttt{majority\_\allowbreak{}vote} & Decoding used at evaluation. \\
\texttt{contamination\_\allowbreak{}check} & O & bool & The study tests overlap between generated data and the benchmark. \\
\multicolumn{4}{@{}l}{\emph{I. Diversity control}} \\
\texttt{diversity\_\allowbreak{}control} & L & any of: \texttt{none}, \texttt{temperature\_\allowbreak{}schedule}, \texttt{entropy\_\allowbreak{}bonus}, \texttt{kl\_\allowbreak{}penalty}, \texttt{rationalization\_\allowbreak{}hints}, \texttt{deduplication}, \texttt{other} & Mechanisms intended to prevent distributional narrowing. \\
\multicolumn{4}{@{}l}{\emph{J. Risk of bias}} \\
\texttt{rob\_\allowbreak{}seeds} & S & one of: \texttt{low}, \texttt{high}, \texttt{unclear} & Low if three or more seeds per configuration are run. \\
\texttt{rob\_\allowbreak{}variance} & S & one of: \texttt{low}, \texttt{high}, \texttt{unclear} & Low if seed dispersion or confidence intervals are reported. \\
\texttt{rob\_\allowbreak{}compute} & S & one of: \texttt{low}, \texttt{high}, \texttt{unclear} & Low if a compute-matched baseline is reported. \\
\texttt{rob\_\allowbreak{}test\_\allowbreak{}tuning} & S & one of: \texttt{low}, \texttt{high}, \texttt{unclear} & Low if hyperparameters are selected on a split disjoint from the test set. \\
\texttt{rob\_\allowbreak{}stopping} & S & one of: \texttt{low}, \texttt{high}, \texttt{unclear} & Low if the number of rounds is fixed before observing test performance. \\
\texttt{rob\_\allowbreak{}judge} & S & one of: \texttt{low}, \texttt{high}, \texttt{unclear} & Low if no LLM judge is used or the judge is independent of the trained model. \\
\multicolumn{4}{@{}l}{\emph{Y. Outcome}} \\
\texttt{iteration} & O & int & Round index t; 0 denotes the base model before the loop. \\
\texttt{value} & O & float in $[0, 1]$ & Metric value as a proportion. \\
\texttt{seed\_\allowbreak{}sd}$^\dagger$ & O & float & Standard deviation across seeds, when reported. \\
\texttt{n\_\allowbreak{}seeds}$^\dagger$ & O & int & Seeds behind the reported value. \\
\texttt{extraction\_\allowbreak{}source} & O & one of: \texttt{table}, \texttt{text}, \texttt{figure\_\allowbreak{}digitized} & Where in the paper the value was read. \\
\end{longtable}

%% file: moderator_table.tex
\begin{tabular}{@{}llrrrrrrr@{}}
\toprule
Moderator & Contrast & $\hat\beta$ & 95\% CI & $p$ & Wald $p$ & df & Holm $p$ & studies\\
\midrule
Signal source & mixed vs external check & 0.16 & [0.03, 0.29] & 0.018 & 0.010 & 14.8 & 0.145 & 55\\
Signal source & self-derived vs external check & 0.30 & [0.12, 0.47] & 0.002 &  & &  & 55\\
Human labels & used vs not used & \ensuremath{-}0.06 & [\ensuremath{-}0.19, 0.07] & 0.326 & 0.326 & 8.7 & 1.000 & 55\\
Update rule & mixed vs filtered SFT & 0.28 & [0.10, 0.47] & 0.006 & 0.241$^\dagger$ & 3.7 & 1.000 & 55\\
Update rule & offline preference vs filtered SFT & 0.19 & [\ensuremath{-}0.04, 0.42] & 0.093 &  & &  & 55\\
Update rule & online policy gradient vs filtered SFT & 0.27 & [0.10, 0.44] & 0.004 &  & &  & 55\\
Update rule & other vs filtered SFT & 0.22 & [\ensuremath{-}3.05, 3.49] & 0.588$^\dagger$ &  & &  & 55\\
Data across rounds & mixed vs accumulate & 0.13 & [\ensuremath{-}0.24, 0.50] & 0.400 & 0.042 & 5.8 & 0.546 & 55\\
Data across rounds & replace vs accumulate & 0.19 & [\ensuremath{-}0.26, 0.65] & 0.270$^\dagger$ &  & &  & 55\\
Data across rounds & single round vs accumulate & \ensuremath{-}0.12 & [\ensuremath{-}0.54, 0.30] & 0.448$^\dagger$ &  & &  & 55\\
Data across rounds & unreported vs accumulate & \ensuremath{-}0.05 & [\ensuremath{-}0.42, 0.33] & 0.764 &  & &  & 55\\
Restart policy & not applicable vs base & 0.17 & [\ensuremath{-}0.11, 0.44] & 0.220 & 0.004 & 9.6 & 0.067 & 55\\
Restart policy & previous vs base & 0.08 & [\ensuremath{-}0.18, 0.35] & 0.513 &  & &  & 55\\
Restart policy & unreported vs base & \ensuremath{-}0.06 & [\ensuremath{-}0.30, 0.19] & 0.611 &  & &  & 55\\
Task origin & mixed vs human pool & \ensuremath{-}0.06 & [\ensuremath{-}0.23, 0.10] & 0.381 & 0.615 & 4.5 & 1.000 & 55\\
Task origin & self-generated vs human pool & \ensuremath{-}0.08 & [\ensuremath{-}0.25, 0.09] & 0.338 &  & &  & 55\\
Task origin & unlabelled test set vs human pool & 0.53 & [\ensuremath{-}1.03, 2.08] & 0.313$^\dagger$ &  & &  & 55\\
Domain & math vs code & 0.19 & [\ensuremath{-}0.06, 0.44] & 0.116 & 0.116 & 8.4 & 1.000 & 55\\
Evaluation & in-distribution vs transfer & 0.16 & [\ensuremath{-}0.18, 0.50] & 0.329 & 0.329 & 14.5 & 1.000 & 55\\
Iteration unit & online steps vs discrete rounds & 0.39 & [0.12, 0.65] & 0.006 & 0.006 & 22.2 & 0.100 & 55\\
Model size & per unit of log parameters & 0.01 & [\ensuremath{-}0.06, 0.08] & 0.738 & 0.738 & 12.0 & 1.000 & 54\\
Base accuracy & per unit of base logit & \ensuremath{-}0.06 & [\ensuremath{-}0.13, 0.00] & 0.054 & 0.054 & 28.2 & 0.648 & 55\\
Model stage & pretrained vs instruction-tuned & 0.36 & [\ensuremath{-}0.04, 0.76] & 0.076 & 0.202 & 10.8 & 1.000 & 55\\
Model stage & reasoning-tuned vs instruction-tuned & 0.13 & [\ensuremath{-}0.14, 0.40] & 0.288 &  & &  & 55\\
Negative samples & used vs not used & 0.23 & [0.07, 0.39] & 0.007 & 0.007 & 16.7 & 0.105 & 55\\
Arm role & proposed vs ablation & 0.07 & [\ensuremath{-}0.02, 0.16] & 0.113 & 0.099 & 15.1 & 1.000 & 55\\
Arm role & re-implemented vs ablation & \ensuremath{-}0.02 & [\ensuremath{-}0.14, 0.09] & 0.682 &  & &  & 55\\
Loop type & online RL vs multi-round & 0.30 & [0.03, 0.58] & 0.029 & 0.002 & 27.4 & 0.046 & 55\\
Loop type & single round vs multi-round & \ensuremath{-}0.15 & [\ensuremath{-}0.29, \ensuremath{-}0.02] & 0.027 &  & &  & 55\\
Model family & Qwen vs other & 0.23 & [0.03, 0.42] & 0.024 & 0.024 & 19.6 & 0.336 & 55\\
Risk of bias & high test-set tuning risk vs other & 0.14 & [\ensuremath{-}0.10, 0.38] & 0.230 & 0.230 & 25.3 & 1.000 & 55\\
Risk of bias & high stopping-rule risk vs other & 0.00 & [\ensuremath{-}0.24, 0.24] & 0.985 & 0.985 & 13.1 & 1.000 & 55\\
Frame & anchor study vs database record & 0.33 & [\ensuremath{-}0.11, 0.77] & 0.106 & 0.106 & 4.4 & 1.000 & 55\\
\bottomrule
\end{tabular}

%% file: included_table.tex
\begin{longtable}{@{}p{0.25\textwidth}p{0.14\textwidth}p{0.14\textwidth}p{0.18\textwidth}r r@{}}
\caption{Studies included in data freeze 1. Signal and update rule refer to the principal arm (Section~\ref{sec:methods}); rounds is the largest number of rounds reported; series counts benchmark-level outcome series.}\label{tab:included}\\
\toprule Study & Signal & Update rule & Base models & Rounds & Series\\ \midrule \endfirsthead
\toprule Study & Signal & Update rule & Base models & Rounds & Series\\ \midrule \endhead
\bottomrule \endfoot
\citet{braun2026leanproverexit} & formal checker & filtered sft & Qwen3.5-4B (v0: LoRA-fine-tuned Lean student) & 30 & 10\\
\citet{chen2024latro} & self judge & online policy gradient & Meta-Llama-3.1-8B-Instruct; Mistral-7B-Instruct-v0.3 (+1) & 6 steps & 6\\
\citet{chen2024overthinking} & answer match & offline preference & QwQ-32B-Preview & 1 & 7\\
\citet{chen2024selfplay} & self play outcome & offline preference & zephyr-7b-sft-full & 4 & 1\\
\citet{cho2025roma} & mixed & offline preference & Qwen3-0.6B & 5 & 6\\
\citet{costello2025tpt} & answer match & filtered sft & Llama-3.2-1B-Instruct; Llama-3.3-70B-Instruct (+2) & 4 & 12\\
\citet{creuscastanyer2026populora} & self play outcome & online policy gradient & Qwen2.5-Coder-7B & 200 steps & 20\\
\citet{du2026dare} & majority vote & online policy gradient & Qwen2.5-Math-1.5B; Qwen2.5-Math-7B (+2) & n/r steps & 12\\
\citet{duan2026grsp} & majority vote & mixed & GLM-4-9B-0414; Qwen3-8B & 23 & 52\\
\citet{feng2026pst} & mixed & other & Gemma-2-2B-Instruct; LLaMA-3.2-1B-Instruct (+1) & 5 & 15\\
\citet{gee2024codeoptimise} & execution tests & offline preference & CodeLlama-13B; CodeLlama-7B (+2) & 1 & 36\\
\citet{guan2025rstarmath} & mixed & filtered sft & Qwen2.5-Math-7B & 3 & 4\\
\citet{huang2023large} & majority vote & filtered sft & PaLM-540B; UL2 20B (pre-trained checkpoint step 2,650,000) & 1 & 7\\
\citet{huang2025rzero} & majority vote & online policy gradient & OctoThinker-3B; OctoThinker-8B (+2) & 3 & 16\\
\citet{huang2025seer} & execution tests & filtered sft & DeepSeek-R1-Distill-Qwen-7B; GLM-Z1-9B-0414 (+1) & 1 & 12\\
\citet{huang2026ace} & execution tests & mixed & Qwen2.5-7B-Instruct; Qwen3-4B-Instruct & 5 & 6\\
\citet{hwang2024selfexplore} & answer match & mixed & Deepseek-Math-7B-Base; Llemma-7B (+1) & 1 & 12\\
\citet{jana2026gasp} & self play outcome & online policy gradient & Qwen2.5-Coder-7B & 50 steps & 14\\
\citet{li2025start} & mixed & filtered sft & QwQ-32B-Preview & 2 & 8\\
\citet{lin2024leanstar} & formal checker & filtered sft & InternLM2-Math-base-7b; InternLM2-Math-plus-7b & 2 & 6\\
\citet{lin2025solver} & execution tests & mixed & Llama-3.1-8B & 3 & 1\\
\citet{liu2024dstc} & execution tests & offline preference & deepseek-coder-33b-instruct; starcoder2-15b-instruct-v0.1 & 1 & 5\\
\citet{liu2024smart} & answer match & filtered sft & Gemma 7B; Mistral 7B (+1) & 5 & 9\\
\citet{liu2026dualphase} & answer match & filtered sft & Qwen2.5-7B-Instruct & 2 & 12\\
\citet{liu2026pmd} & mixed & other & OLMo3-Instruct-7B; Qwen3-8B & 20 steps & 6\\
\citet{luo2025selftrainingtooluse} & answer match & filtered sft & Meta-Llama-3-8B-Instruct & 1 & 3\\
\citet{munkhbat2025concise} & answer match & filtered sft & DeepSeekMath-7B (post-trained); Gemma-2-2B (post-trained) (+3) & 1 & 10\\
\citet{ni2024next} & execution tests & filtered sft & PaLM 2-L (Unicorn) & 10 & 40\\
\citet{pang2024iterative} & answer match & offline preference & Llama-2-70b-chat & 4 & 7\\
\citet{peng2026sage} & mixed & online policy gradient & Qwen2.5-3B-Instruct; Qwen2.5-7B-Instruct (+1) & 200 steps & 36\\
\citet{samanta2025maca} & majority vote & offline preference & Llama-3.1-8B-Instruct; Llama-3.2-3B-Instruct (+2) & 1 & 18\\
\citet{singh2025sphere} & mixed & offline preference & DeepSeek-R1-Distill-Qwen-7B; Qwen2.5-7B-Instruct (+1) & 1 & 15\\
\citet{tao2024codetranslation} & execution tests & filtered sft & CodeLlama-13B & 1 & 6\\
\citet{wang2025east} & answer match & filtered sft & Llama-3.1-8B-Instruct; Llama-3.2-1B-Instruct & 1 & 12\\
\citet{wang2025planlearn} & mixed & mixed & Meta-Llama-3-8B; Qwen2.5-3B (+1) & 2 & 18\\
\citet{wang2025srlm} & mixed & filtered sft & Llama-3.1-8B; Mistral-7B-v0.3 (+1) & 5 & 6\\
\citet{wang2025temporalselfrewarding} & self judge & offline preference & Llama-3.1-8B & 4 & 4\\
\citet{wu2024inversecoder} & self judge & filtered sft & CodeLlama-Python-13B; CodeLlama-Python-7B (+1) & 2 & 9\\
\citet{wu2026benchevolver} & execution tests & online policy gradient & gpt-oss-20b & n/r steps & 4\\
\citet{xie2024mctsdpo} & mixed & offline preference & Llama-2-13B + SFT on Arithmo; Mistral-7B (v0.1) + SFT on Arithmo & n/r steps & 11\\
\citet{yang2025trapo} & mixed & online policy gradient & DeepSeek-R1-Distill-Qwen-1.5B; Llama-3.1-8B-Instruct (+1) & n/r steps & 18\\
\citet{yeom2026epicar} & answer match & filtered sft & Llama-3-3B (paper label; exact checkpoint unstated); Llama-3.1-8B (+4) & 3 & 12\\
\citet{yu2024siam} & mixed & mixed & DeepSeek-Coder-7B-Instruct-v1.5; Meta-Llama-3-8B-Instruct (+1) & 2 & 25\\
\citet{yuan2023rft} & answer match & filtered sft & LLaMA-13B; LLaMA-33B (+3) & 1 & 10\\
\citet{yuan2025dpsdp} & answer match & offline preference & Llama-3.1-8B-Instruct; Ministral-8B-Instruct-2410 (+1) & 1 & 22\\
\citet{yuan2025marshal} & self play outcome & online policy gradient & Qwen3-4B & 200 steps & 8\\
\citet{zelikman2022star} & answer match & filtered sft & GPT-J-6B & 46 & 2\\
\citet{zelikman2024quietstar} & self judge & online policy gradient & Mistral-7B-v0.1 & n/r steps & 3\\
\citet{zhang2025corewarding} & majority vote & online policy gradient & Llama-3.2-3B-Instruct; Qwen3-4B-Base (+1) & 220 steps & 30\\
\citet{zhang2025rftt} & answer match & filtered sft & LLaMA-3.1-8B-Instruct & 1 & 2\\
\citet{zhang2025tokensqueeze} & answer match & mixed & DeepSeek-R1-Distill-Qwen-1.5B; DeepSeek-R1-Distill-Qwen-7B & 1 & 16\\
\citet{zhao2025absolute} & self play outcome & online policy gradient & Llama-3.1-8B; Qwen2.5-14B (+4) & 500 steps & 24\\
\citet{zhao2025spoc} & answer match & filtered sft & DeepSeek-R1-Distill-Llama-70B; DeepSeek-R1-Distill-Llama-8B (+3) & 2 & 18\\
\citet{zhoubian2025restrl} & execution tests & online policy gradient & OpenCodeInterpreter-DS-6.7B; Qwen2.5-Coder-7B-Instruct (+2) & 2 & 24\\
\citet{zuo2025ttrl} & majority vote & online policy gradient & Llama-3.1-8B-Instruct; Qwen2.5-32B (+4) & 80 steps & 12\\
\end{longtable}

%% file: main.bbl
\begin{thebibliography}{100}
\providecommand{\natexlab}[1]{#1}
\providecommand{\url}[1]{\texttt{#1}}
\expandafter\ifx\csname urlstyle\endcsname\relax
  \providecommand{\doi}[1]{doi: #1}\else
  \providecommand{\doi}{doi: \begingroup \urlstyle{rm}\Url}\fi

\bibitem[Anthony et~al.(2017)Anthony, Tian, and Barber]{anthony2017thinking}
Thomas Anthony, Zheng Tian, and David Barber.
\newblock Thinking fast and slow with deep learning and tree search.
\newblock In \emph{Advances in Neural Information Processing Systems},
  volume~30. Curran Associates, Inc., 2017.
\newblock URL
  \url{https://proceedings.neurips.cc/paper_files/paper/2017/hash/d8e1344e27a5b08cdfd5d027d9b8d6de-Abstract.html}.

\bibitem[Braun(2026)]{braun2026leanproverexit}
Bertil Braun.
\newblock Training a {4B} {Lean} prover with search and reinforcement learning:
  {A} {Matched-Budget} comparison of expert iteration and {GRPO}.
\newblock arXiv preprint arXiv:2612.08936, 2026.

\bibitem[Chen et~al.(2024{\natexlab{a}})Chen, Feng, Liu, Yao, Prabhakar,
  Heinecke, Ho, Mui, Savarese, Xiong, and Wang]{chen2024latro}
Haolin Chen, Yihao Feng, Zuxin Liu, Weiran Yao, Akshara Prabhakar, Shelby
  Heinecke, Ricky Ho, Phil Mui, Silvio Savarese, Caiming Xiong, and Huan Wang.
\newblock Language models are hidden reasoners: Unlocking latent reasoning
  capabilities via {Self-Rewarding}.
\newblock arXiv preprint arXiv:2411.04282, 2024{\natexlab{a}}.

\bibitem[Chen et~al.(2021)Chen, Tworek, Jun, Yuan, Pinto, Kaplan, Edwards,
  Burda, Joseph, Brockman, Ray, Puri, Krueger, Petrov, Khlaaf, Sastry, Mishkin,
  Chan, Gray, Ryder, Pavlov, Power, Kaiser, Bavarian, Winter, Tillet, Such,
  Cummings, Plappert, Chantzis, Barnes, Herbert-Voss, Guss, Nichol, Paino,
  Tezak, Tang, Babuschkin, Balaji, Jain, Saunders, Hesse, Carr, Leike, Achiam,
  Misra, Morikawa, Radford, Knight, Brundage, Murati, Mayer, Welinder, McGrew,
  Amodei, McCandlish, Sutskever, and Zaremba]{chen2021evaluating}
Mark Chen, Jerry Tworek, Heewoo Jun, Qiming Yuan, Henrique Ponde de~Oliveira
  Pinto, Jared Kaplan, Harri Edwards, Yuri Burda, Nicholas Joseph, Greg
  Brockman, Alex Ray, Raul Puri, Gretchen Krueger, Michael Petrov, Heidy
  Khlaaf, Girish Sastry, Pamela Mishkin, Brooke Chan, Scott Gray, Nick Ryder,
  Mikhail Pavlov, Alethea Power, Lukasz Kaiser, Mohammad Bavarian, Clemens
  Winter, Philippe Tillet, Felipe~Petroski Such, Dave Cummings, Matthias
  Plappert, Fotios Chantzis, Elizabeth Barnes, Ariel Herbert-Voss,
  William~Hebgen Guss, Alex Nichol, Alex Paino, Nikolas Tezak, Jie Tang, Igor
  Babuschkin, Suchir Balaji, Shantanu Jain, William Saunders, Christopher
  Hesse, Andrew~N. Carr, Jan Leike, Josh Achiam, Vedant Misra, Evan Morikawa,
  Alec Radford, Matthew Knight, Miles Brundage, Mira Murati, Katie Mayer, Peter
  Welinder, Bob McGrew, Dario Amodei, Sam McCandlish, Ilya Sutskever, and
  Wojciech Zaremba.
\newblock Evaluating large language models trained on code.
\newblock arXiv preprint arXiv:2107.03374, 2021.

\bibitem[Chen et~al.(2026)Chen, Wang, and Qu]{chen2026recursive}
Mingguang Chen, Licheng Wang, and Bo~Qu.
\newblock Recursive {Self-Improvement} in {AI}: From bounded {Self-Refinement}
  to autonomous research loops.
\newblock arXiv preprint arXiv:2607.07663, 2026.

\bibitem[Chen et~al.(2025)Chen, Xu, Liang, He, Pang, Yu, Song, Liu, Zhou,
  Zhang, Wang, Tu, Mi, and Yu]{chen2024overthinking}
Xingyu Chen, Jiahao Xu, Tian Liang, Zhiwei He, Jianhui Pang, Dian Yu, Linfeng
  Song, Qiuzhi Liu, Mengfei Zhou, Zhuosheng Zhang, Rui Wang, Zhaopeng Tu,
  Haitao Mi, and Dong Yu.
\newblock Do {{NOT}} think that much for 2+3=? {O}n the overthinking of long
  reasoning models.
\newblock In \emph{Proceedings of the 42nd International Conference on Machine
  Learning}, volume 267, pages 9487--9499. PMLR, 2025.
\newblock URL \url{https://proceedings.mlr.press/v267/chen25bx.html}.

\bibitem[Chen et~al.(2024{\natexlab{b}})Chen, Deng, Yuan, Ji, and
  Gu]{chen2024selfplay}
Zixiang Chen, Yihe Deng, Huizhuo Yuan, Kaixuan Ji, and Quanquan Gu.
\newblock {Self-Play} {Fine-Tuning} converts weak language models to strong
  language models.
\newblock In \emph{Proceedings of the 41st International Conference on Machine
  Learning}, volume 235, pages 6621--6642. PMLR, 2024{\natexlab{b}}.
\newblock URL \url{https://proceedings.mlr.press/v235/chen24j.html}.

\bibitem[Cheung(2014)]{cheung2014modeling}
Mike W.-L. Cheung.
\newblock Modeling dependent effect sizes with three-level meta-analyses: {A}
  structural equation modeling approach.
\newblock \emph{Psychological Methods}, 19\penalty0 (2):\penalty0 211--229,
  2014.
\newblock \doi{10.1037/a0032968}.

\bibitem[Cho et~al.(2025)Cho, Zhang, Fehri, Wang, Chunara, Cai, and
  Song]{cho2025roma}
Dongkyu Cho, Amy B.~Z. Zhang, Bilel Fehri, Sheng Wang, Rumi Chunara, Hengrui
  Cai, and Rui Song.
\newblock Correct reasoning paths visit shared decision pivots.
\newblock arXiv preprint arXiv:2509.21549, 2025.

\bibitem[Clopper and Pearson(1934)]{clopper1934use}
C.~J. Clopper and E.~S. Pearson.
\newblock The use of confidence or fiducial limits illustrated in the case of
  the binomial.
\newblock \emph{Biometrika}, 26\penalty0 (4):\penalty0 404--413, 1934.
\newblock \doi{10.1093/biomet/26.4.404}.

\bibitem[Cobbe et~al.(2021)Cobbe, Kosaraju, Bavarian, Chen, Jun, Kaiser,
  Plappert, Tworek, Hilton, Nakano, Hesse, and Schulman]{cobbe2021training}
Karl Cobbe, Vineet Kosaraju, Mohammad Bavarian, Mark Chen, Heewoo Jun, Lukasz
  Kaiser, Matthias Plappert, Jerry Tworek, Jacob Hilton, Reiichiro Nakano,
  Christopher Hesse, and John Schulman.
\newblock Training verifiers to solve math word problems.
\newblock arXiv preprint arXiv:2110.14168, 2021.

\bibitem[Cohen(1960)]{cohen1960coefficient}
Jacob Cohen.
\newblock {A} coefficient of agreement for nominal scales.
\newblock \emph{Educational and Psychological Measurement}, 20\penalty0
  (1):\penalty0 37--46, 1960.
\newblock \doi{10.1177/001316446002000104}.

\bibitem[Costello et~al.(2025)Costello, Guo, Goldie, and
  Mirhoseini]{costello2025tpt}
Caia Costello, Simon Guo, Anna Goldie, and Azalia Mirhoseini.
\newblock Think, prune, train, improve: Scaling reasoning without scaling
  models.
\newblock arXiv preprint arXiv:2504.18116, 2025.

\bibitem[Creus~Castanyer et~al.(2026)Creus~Castanyer, Bradway, Wolf, Lin,
  Mavor-Parker, and Sargent]{creuscastanyer2026populora}
Roger Creus~Castanyer, Geoffrey Bradway, Lorenz Wolf, Maxwill Lin, Augustine~N.
  Mavor-Parker, and Matthew~James Sargent.
\newblock {PopuLoRA}: {Co-Evolving} {LLM} populations for reasoning
  {Self-Play}.
\newblock arXiv preprint arXiv:2605.16727, 2026.

\bibitem[Du et~al.(2026)Du, Huang, and Li]{du2026dare}
Bodong Du, Xuanqi Huang, and Xiaomeng Li.
\newblock {Distribution-Aware} reward estimation for {Test-Time} reinforcement
  learning.
\newblock arXiv preprint arXiv:2601.21804, 2026.

\bibitem[Duan(2026)]{duan2026grsp}
Xiaoxian Duan.
\newblock Making {Self-Play} generalize for {LLM} recursive {Self-Improvement}.
\newblock arXiv preprint arXiv:2612.09570, 2026.

\bibitem[Dubois et~al.(2024)Dubois, Galambosi, Liang, and
  Hashimoto]{dubois2024length}
Yann Dubois, Balázs Galambosi, Percy Liang, and Tatsunori~B. Hashimoto.
\newblock {Length-Controlled} {AlpacaEval}: {A} simple way to debias automatic
  evaluators.
\newblock arXiv preprint arXiv:2404.04475, 2024.

\bibitem[Egger et~al.(1997)Egger, Davey~Smith, Schneider, and
  Minder]{egger1997bias}
Matthias Egger, George Davey~Smith, Martin Schneider, and Christoph Minder.
\newblock Bias in meta-analysis detected by a simple, graphical test.
\newblock \emph{BMJ}, 315\penalty0 (7109):\penalty0 629--634, 1997.
\newblock \doi{10.1136/bmj.315.7109.629}.

\bibitem[Feng et~al.(2026)Feng, Zhang, Nie, Kakade, and Chen]{feng2026pst}
Shi Feng, Hanlin Zhang, Fan Nie, Sham Kakade, and Yiling Chen.
\newblock {Peer-Predictive} {Self-Training} for language model reasoning.
\newblock arXiv preprint arXiv:2604.13356, 2026.

\bibitem[Gee et~al.(2025)Gee, Gritta, Lampouras, and
  Iacobacci]{gee2024codeoptimise}
Leonidas Gee, Milan Gritta, Gerasimos Lampouras, and Ignacio Iacobacci.
\newblock {Code-Optimise}: {Self-Generated} preference data for correctness and
  efficiency.
\newblock In \emph{Findings of the {A}ssociation for {C}omputational
  {L}inguistics: {NAACL} 2025}, pages 79--94. Association for Computational
  Linguistics, 2025.
\newblock \doi{10.18653/v1/2025.findings-naacl.5}.

\bibitem[Gerstgrasser et~al.(2024)Gerstgrasser, Schaeffer, Dey, Rafailov,
  Sleight, Hughes, Korbak, Agrawal, Pai, Gromov, Roberts, Yang, Donoho, and
  Koyejo]{gerstgrasser2024model}
Matthias Gerstgrasser, Rylan Schaeffer, Apratim Dey, Rafael Rafailov, Henry
  Sleight, John Hughes, Tomasz Korbak, Rajashree Agrawal, Dhruv Pai, Andrey
  Gromov, Daniel~A. Roberts, Diyi Yang, David~L. Donoho, and Sanmi Koyejo.
\newblock Is model collapse inevitable? {Breaking} the curse of recursion by
  accumulating real and synthetic data.
\newblock arXiv preprint arXiv:2404.01413, 2024.

\bibitem[Good(1966)]{good1966speculations}
Irving~John Good.
\newblock Speculations concerning the first ultraintelligent machine.
\newblock In \emph{Advances in Computers}, volume~6, pages 31--88. Elsevier,
  1966.
\newblock \doi{10.1016/s0065-2458(08)60418-0}.

\bibitem[Guan et~al.(2025)Guan, Zhang, Liu, Shang, Sun, Zhu, Yang, and
  Yang]{guan2025rstarmath}
Xinyu Guan, Li~Lyna Zhang, Yifei Liu, Ning Shang, Youran Sun, Yi~Zhu, Fan Yang,
  and Mao Yang.
\newblock {r{S}tar-Math}: Small {{LLM}s} can master math reasoning with
  {Self-Evolved} deep thinking.
\newblock In \emph{Proceedings of the 42nd International Conference on Machine
  Learning}, volume 267, pages 20640--20661. PMLR, 2025.
\newblock URL \url{https://proceedings.mlr.press/v267/guan25f.html}.

\bibitem[Gulcehre et~al.(2023)Gulcehre, Le~Paine, Srinivasan, Konyushkova,
  Weerts, Sharma, Siddhant, Ahern, Wang, Gu, Macherey, Doucet, Firat, and
  de~Freitas]{gulcehre2023reinforced}
Caglar Gulcehre, Tom Le~Paine, Srivatsan Srinivasan, Ksenia Konyushkova, Lotte
  Weerts, Abhishek Sharma, Aditya Siddhant, Alex Ahern, Miaosen Wang, Chenjie
  Gu, Wolfgang Macherey, Arnaud Doucet, Orhan Firat, and Nando de~Freitas.
\newblock Reinforced {Self-Training} ({ReST}) for language modeling.
\newblock arXiv preprint arXiv:2308.08998, 2023.

\bibitem[Guo et~al.(2025)Guo, Yang, Zhang, Song, Wang, Zhu, Xu, Zhang, Ma, Bi,
  Zhang, Yu, Wu, Wu, Gou, Shao, Li, Gao, Liu, Xue, Wang, Wu, Feng, Lu, Zhao,
  Deng, Ruan, Dai, Chen, Ji, Li, Lin, Dai, Luo, Hao, Chen, Li, Zhang, Xu, Ding,
  Gao, Qu, Li, Guo, Li, Chen, Yuan, Tu, Qiu, Li, Cai, Ni, Liang, Chen, Dong,
  Hu, You, Gao, Guan, Huang, Yu, Wang, Zhang, Zhao, Wang, Zhang, Xu, Xia,
  Zhang, Zhang, Tang, Zhou, Li, Wang, Li, Tian, Huang, Zhang, Wang, Chen, Du,
  Ge, Zhang, Pan, Wang, Chen, Jin, Chen, Lu, Zhou, Chen, Ye, Wang, Yu, Zhou,
  Pan, Li, Zhou, Wu, Yun, Pei, Sun, Wang, Zeng, Liu, Liang, Gao, Yu, Zhang,
  Xiao, An, Liu, Wang, Chen, Nie, Cheng, Liu, Xie, Liu, Yang, Li, Su, Lin, Li,
  Jin, Shen, Chen, Sun, Wang, Song, Zhou, Wang, Shan, Li, Wang, Wei, Zhang, Xu,
  Li, Zhao, Sun, Wang, Yu, Zhang, Shi, Xiong, He, Piao, Wang, Tan, Ma, Liu,
  Guo, Ou, Wang, Gong, Zou, He, Xiong, Luo, You, Liu, Zhou, Zhu, Huang, Li,
  Zheng, Zhu, Ma, Tang, Zha, Yan, Ren, Ren, Sha, Fu, Xu, Xie, Zhang, Hao, Ma,
  Yan, Wu, Gu, Zhu, Liu, Li, Xie, Song, Pan, Huang, Xu, Zhang, and
  Zhang]{guo2025deepseekr1}
Daya Guo, Dejian Yang, Haowei Zhang, Junxiao Song, Peiyi Wang, Qihao Zhu,
  Runxin Xu, Ruoyu Zhang, Shirong Ma, Xiao Bi, Xiaokang Zhang, Xingkai Yu,
  Yu~Wu, Z.~F. Wu, Zhibin Gou, Zhihong Shao, Zhuoshu Li, Ziyi Gao, Aixin Liu,
  Bing Xue, Bingxuan Wang, Bochao Wu, Bei Feng, Chengda Lu, Chenggang Zhao,
  Chengqi Deng, Chong Ruan, Damai Dai, Deli Chen, Dongjie Ji, Erhang Li,
  Fangyun Lin, Fucong Dai, Fuli Luo, Guangbo Hao, Guanting Chen, Guowei Li,
  H.~Zhang, Hanwei Xu, Honghui Ding, Huazuo Gao, Hui Qu, Hui Li, Jianzhong Guo,
  Jiashi Li, Jingchang Chen, Jingyang Yuan, Jinhao Tu, Junjie Qiu, Junlong Li,
  J.~L. Cai, Jiaqi Ni, Jian Liang, Jin Chen, Kai Dong, Kai Hu, Kaichao You,
  Kaige Gao, Kang Guan, Kexin Huang, Kuai Yu, Lean Wang, Lecong Zhang, Liang
  Zhao, Litong Wang, Liyue Zhang, Lei Xu, Leyi Xia, Mingchuan Zhang, Minghua
  Zhang, Minghui Tang, Mingxu Zhou, Meng Li, Miaojun Wang, Mingming Li, Ning
  Tian, Panpan Huang, Peng Zhang, Qiancheng Wang, Qinyu Chen, Qiushi Du, Ruiqi
  Ge, Ruisong Zhang, Ruizhe Pan, Runji Wang, R.~J. Chen, R.~L. Jin, Ruyi Chen,
  Shanghao Lu, Shangyan Zhou, Shanhuang Chen, Shengfeng Ye, Shiyu Wang,
  Shuiping Yu, Shunfeng Zhou, Shuting Pan, S.~S. Li, Shuang Zhou, Shaoqing Wu,
  Tao Yun, Tian Pei, Tianyu Sun, T.~Wang, Wangding Zeng, Wen Liu, Wenfeng
  Liang, Wenjun Gao, Wenqin Yu, Wentao Zhang, W.~L. Xiao, Wei An, Xiaodong Liu,
  Xiaohan Wang, Xiaokang Chen, Xiaotao Nie, Xin Cheng, Xin Liu, Xin Xie,
  Xingchao Liu, Xinyu Yang, Xinyuan Li, Xuecheng Su, Xuheng Lin, X.~Q. Li,
  Xiangyue Jin, Xiaojin Shen, Xiaosha Chen, Xiaowen Sun, Xiaoxiang Wang, Xinnan
  Song, Xinyi Zhou, Xianzu Wang, Xinxia Shan, Y.~K. Li, Y.~Q. Wang, Y.~X. Wei,
  Yang Zhang, Yanhong Xu, Yao Li, Yao Zhao, Yaofeng Sun, Yaohui Wang, Yi~Yu,
  Yichao Zhang, Yifan Shi, Yiliang Xiong, Ying He, Yishi Piao, Yisong Wang,
  Yixuan Tan, Yiyang Ma, Yiyuan Liu, Yongqiang Guo, Yuan Ou, Yuduan Wang, Yue
  Gong, Yuheng Zou, Yujia He, Yunfan Xiong, Yuxiang Luo, Yuxiang You, Yuxuan
  Liu, Yuyang Zhou, Y.~X. Zhu, Yanping Huang, Yaohui Li, Yi~Zheng, Yuchen Zhu,
  Yunxian Ma, Ying Tang, Yukun Zha, Yuting Yan, Z.~Z. Ren, Zehui Ren, Zhangli
  Sha, Zhe Fu, Zhean Xu, Zhenda Xie, Zhengyan Zhang, Zhewen Hao, Zhicheng Ma,
  Zhigang Yan, Zhiyu Wu, Zihui Gu, Zijia Zhu, Zijun Liu, Zilin Li, Ziwei Xie,
  Ziyang Song, Zizheng Pan, Zhen Huang, Zhipeng Xu, Zhongyu Zhang, and Zhen
  Zhang.
\newblock {DeepSeek-R1} incentivizes reasoning in {LLMs} through reinforcement
  learning.
\newblock \emph{Nature}, 645\penalty0 (8081):\penalty0 633--638, 2025.
\newblock \doi{10.1038/s41586-025-09422-z}.

\bibitem[Hedges et~al.(2010)Hedges, Tipton, and Johnson]{hedges2010robust}
Larry~V. Hedges, Elizabeth Tipton, and Matthew~C. Johnson.
\newblock Robust variance estimation in meta-regression with dependent effect
  size estimates.
\newblock \emph{Research Synthesis Methods}, 1\penalty0 (1):\penalty0 39--65,
  2010.
\newblock \doi{10.1002/jrsm.5}.

\bibitem[Hendrycks et~al.(2021)Hendrycks, Burns, Kadavath, Arora, Basart, Tang,
  Song, and Steinhardt]{hendrycks2021measuring}
Dan Hendrycks, Collin Burns, Saurav Kadavath, Akul Arora, Steven Basart, Eric
  Tang, Dawn Song, and Jacob Steinhardt.
\newblock Measuring mathematical problem solving with the {MATH} dataset.
\newblock In \emph{Proceedings of the Neural Information Processing Systems
  Track on Datasets and Benchmarks}, volume~1, 2021.
\newblock URL
  \url{https://datasets-benchmarks-proceedings.neurips.cc/paper_files/paper/2021/hash/be83ab3ecd0db773eb2dc1b0a17836a1-Abstract-round2.html}.

\bibitem[Higgins and Thompson(2002)]{higgins2002quantifying}
Julian P.~T. Higgins and Simon~G. Thompson.
\newblock Quantifying heterogeneity in a meta-analysis.
\newblock \emph{Statistics in Medicine}, 21\penalty0 (11):\penalty0 1539--1558,
  2002.
\newblock \doi{10.1002/sim.1186}.

\bibitem[Hosseini et~al.(2024)Hosseini, Yuan, Malkin, Courville, Sordoni, and
  Agarwal]{hosseini2024vstar}
Arian Hosseini, Xingdi Yuan, Nikolay Malkin, Aaron Courville, Alessandro
  Sordoni, and Rishabh Agarwal.
\newblock {V-STaR}: Training verifiers for {Self-Taught} reasoners.
\newblock arXiv preprint arXiv:2402.06457, 2024.

\bibitem[Hu et~al.(2025)Hu, Lu, and Clune]{hu2025automated}
Shengran Hu, Cong Lu, and Jeff Clune.
\newblock Automated design of agentic systems.
\newblock In \emph{International Conference on Learning Representations},
  volume 2025, pages 21344--21377, 2025.
\newblock URL
  \url{https://proceedings.iclr.cc/paper_files/paper/2025/hash/36b7acf6f6010652b3f2a433774a66fe-Abstract-Conference.html}.

\bibitem[Huang et~al.(2025)Huang, Block, Foster, Rohatgi, Zhang, Simchowitz,
  Ash, and Krishnamurthy]{huang2025selfimprovement}
Audrey Huang, Adam Block, Dylan Foster, Dhruv Rohatgi, Cyril Zhang, Max
  Simchowitz, Jordan Ash, and Akshay Krishnamurthy.
\newblock {Self-Improvement} in language models: The sharpening mechanism.
\newblock In \emph{International Conference on Learning Representations},
  volume 2025, pages 76687--76739, 2025.
\newblock URL
  \url{https://proceedings.iclr.cc/paper_files/paper/2025/hash/bee8c2bc757f6bbc3efd7cf1b979f0c9-Abstract-Conference.html}.

\bibitem[Huang et~al.(2026{\natexlab{a}})Huang, Yu, Wang, Zhang, Li, Li, Huang,
  Mi, and Yu]{huang2025rzero}
Chengsong Huang, Wenhao Yu, Xiaoyang Wang, Hongming Zhang, Zongxia Li, Ruosen
  Li, Jiaxin Huang, Haitao Mi, and Dong Yu.
\newblock {R-Zero}: {Self-Evolving} reasoning {LLM} from zero data.
\newblock In \emph{International Conference on Learning Representations},
  volume 2026, pages 130770--130790, 2026{\natexlab{a}}.
\newblock URL
  \url{https://proceedings.iclr.cc/paper_files/paper/2026/hash/d49b9aacebda61051166335af6fd3061-Abstract-Conference.html}.

\bibitem[Huang et~al.(2023)Huang, Gu, Hou, Wu, Wang, Yu, and
  Han]{huang2023large}
Jiaxin Huang, Shixiang Gu, Le~Hou, Yuexin Wu, Xuezhi Wang, Hongkun Yu, and
  Jiawei Han.
\newblock Large language models can {Self-Improve}.
\newblock In \emph{Proceedings of the 2023 Conference on Empirical Methods in
  Natural Language Processing}, pages 1051--1068. Association for Computational
  Linguistics, 2023.
\newblock \doi{10.18653/v1/2023.emnlp-main.67}.

\bibitem[Huang et~al.(2026{\natexlab{b}})Huang, Liu, Hu, Xu, Bao, and
  Xia]{huang2025seer}
Kerui Huang, Shuhan Liu, Xing Hu, Tongtong Xu, Lingfeng Bao, and Xin Xia.
\newblock {SEER}: {Self-Enhancing} {Chain-of-Thought} compression for reasoning
  models.
\newblock \emph{Proceedings of the ACM on Software Engineering}, 3\penalty0
  (ISSTA):\penalty0 664--686, 2026{\natexlab{b}}.
\newblock \doi{10.1145/3832120}.

\bibitem[Huang et~al.(2026{\natexlab{c}})Huang, Yu, and Wei]{huang2026ace}
Yixu Huang, Xinglei Yu, and Zhongyu Wei.
\newblock {ACE}: {Self-Evolving} {LLM} coding framework via adversarial unit
  test generation and preference optimization.
\newblock arXiv preprint arXiv:2605.16299, 2026{\natexlab{c}}.

\bibitem[Hwang et~al.(2024)Hwang, Kim, Kim, Ye, and Seo]{hwang2024selfexplore}
Hyeonbin Hwang, Doyoung Kim, Seungone Kim, Seonghyeon Ye, and Minjoon Seo.
\newblock {Self-Explore}: Enhancing mathematical reasoning in language models
  with fine-grained rewards.
\newblock In \emph{Findings of the Association for Computational Linguistics:
  EMNLP 2024}, pages 1444--1466. Association for Computational Linguistics,
  2024.
\newblock \doi{10.18653/v1/2024.findings-emnlp.78}.

\bibitem[Jana et~al.(2026)Jana, Sancaktar, Daniš, Martius, Orvieto, and
  Kolev]{jana2026gasp}
Swadesh Jana, Cansu Sancaktar, Tomáš Daniš, Georg Martius, Antonio Orvieto,
  and Pavel Kolev.
\newblock {GASP}: Guided asymmetric {Self-Play} for coding {LLMs}.
\newblock arXiv preprint arXiv:2603.15957, 2026.

\bibitem[Lambert et~al.(2024)Lambert, Morrison, Pyatkin, Huang, Ivison,
  Brahman, Miranda, Liu, Dziri, Lyu, Gu, Malik, Graf, Hwang, Yang, Le~Bras,
  Tafjord, Wilhelm, Soldaini, Smith, Wang, Dasigi, and
  Hajishirzi]{lambert2024tulu}
Nathan Lambert, Jacob Morrison, Valentina Pyatkin, Shengyi Huang, Hamish
  Ivison, Faeze Brahman, Lester James~V. Miranda, Alisa Liu, Nouha Dziri, Shane
  Lyu, Yuling Gu, Saumya Malik, Victoria Graf, Jena~D. Hwang, Jiangjiang Yang,
  Ronan Le~Bras, Oyvind Tafjord, Chris Wilhelm, Luca Soldaini, Noah~A. Smith,
  Yizhong Wang, Pradeep Dasigi, and Hannaneh Hajishirzi.
\newblock {Tulu} 3: Pushing frontiers in open language model {Post-Training}.
\newblock arXiv preprint arXiv:2411.15124, 2024.

\bibitem[Landis and Koch(1977)]{landis1977measurement}
J.~Richard Landis and Gary~G. Koch.
\newblock The measurement of observer agreement for categorical data.
\newblock \emph{Biometrics}, 33\penalty0 (1):\penalty0 159--174, 1977.
\newblock \doi{10.2307/2529310}.

\bibitem[Li et~al.(2025)Li, Xue, Zhang, Yang, Zhang, Yu, Hui, Lin, Wang, and
  Liu]{li2025start}
Chengpeng Li, Mingfeng Xue, Zhenru Zhang, Jiaxi Yang, Beichen Zhang, Bowen Yu,
  Binyuan Hui, Junyang Lin, Xiang Wang, and Dayiheng Liu.
\newblock {{START}}: Self-taught reasoner with tools.
\newblock In \emph{Proceedings of the 2025 Conference on Empirical Methods in
  Natural Language Processing}, pages 13512--13553. Association for
  Computational Linguistics, 2025.
\newblock \doi{10.18653/v1/2025.emnlp-main.683}.

\bibitem[Lin et~al.(2025{\natexlab{a}})Lin, Sun, Welleck, and
  Yang]{lin2024leanstar}
Haohan Lin, Zhiqing Sun, Sean Welleck, and Yiming Yang.
\newblock {Lean-STaR}: Learning to interleave thinking and proving.
\newblock In \emph{International Conference on Learning Representations},
  volume 2025, pages 66041--66062, 2025{\natexlab{a}}.
\newblock URL
  \url{https://proceedings.iclr.cc/paper_files/paper/2025/hash/a5357781c204d4412e44ed9cbcdb08d5-Abstract-Conference.html}.

\bibitem[Lin et~al.(2025{\natexlab{b}})Lin, Shen, Kulikov, Shang, Weston, and
  Nie]{lin2025solver}
Zi~Lin, Sheng Shen, Ilia Kulikov, Jingbo Shang, Jason Weston, and Yixin Nie.
\newblock Learning to solve and verify: {A} {Self-Play} framework for code and
  test generation.
\newblock arXiv preprint arXiv:2502.14948, 2025{\natexlab{b}}.

\bibitem[Liu et~al.(2024{\natexlab{a}})Liu, Shridhar, Prajapat, Xia, and
  Sachan]{liu2024smart}
Rongxing Liu, Kumar Shridhar, Manish Prajapat, Patrick Xia, and Mrinmaya
  Sachan.
\newblock {SMART}: Self-learning meta-strategy agent for reasoning tasks.
\newblock arXiv preprint arXiv:2410.16128, 2024{\natexlab{a}}.

\bibitem[Liu et~al.(2026{\natexlab{a}})Liu, Huang, Peng, Chen, Song, Li, and
  Sun]{liu2026dualphase}
ShaoZhen Liu, Xinting Huang, Houwen Peng, Xin Chen, Xinyang Song, Qi~Li, and
  Zhenan Sun.
\newblock {Dual-Phase} {LLM} reasoning: {Self-Evolved} mathematical frameworks.
\newblock arXiv preprint arXiv:2601.05616, 2026{\natexlab{a}}.

\bibitem[Liu et~al.(2026{\natexlab{b}})Liu, Bansal, Pang, Li, Liu, Ming, Ke,
  Joty, and Yavuz]{liu2026pmd}
Ye~Liu, Srijan Bansal, Bo~Pang, Yang Li, Zeyu~Leo Liu, Yifei Ming, Zixuan Ke,
  Shafiq Joty, and Semih Yavuz.
\newblock Procedural memory distillation: Online reflection for
  {Self-Improving} language models.
\newblock arXiv preprint arXiv:2607.01480, 2026{\natexlab{b}}.

\bibitem[Liu et~al.(2024{\natexlab{b}})Liu, Zhang, Liu, Liu, Yang, and
  Wang]{liu2024dstc}
Zhihan Liu, Shenao Zhang, Yongfei Liu, Boyi Liu, Yingxiang Yang, and Zhaoran
  Wang.
\newblock {DSTC}: Direct preference learning with only {Self-Generated} tests
  and code to improve code {LMs}.
\newblock arXiv preprint arXiv:2411.13611, 2024{\natexlab{b}}.

\bibitem[Luo et~al.(2025)Luo, Gema, He, Van~Krieken, Lesci, and
  Minervini]{luo2025selftrainingtooluse}
Ne~Luo, Aryo~Pradipta Gema, Xuanli He, Emile Van~Krieken, Pietro Lesci, and
  Pasquale Minervini.
\newblock {Self-Training} large language models for {Tool-Use} without
  demonstrations.
\newblock In \emph{Findings of the {A}ssociation for {C}omputational
  {L}inguistics: {NAACL} 2025}, pages 1253--1271. Association for Computational
  Linguistics, 2025.
\newblock \doi{10.18653/v1/2025.findings-naacl.69}.

\bibitem[Madaan et~al.(2023)Madaan, Tandon, Gupta, Hallinan, Gao, Wiegreffe,
  Alon, Dziri, Prabhumoye, Yang, Gupta, Majumder, Hermann, Welleck,
  Yazdanbakhsh, and Clark]{madaan2023selfrefine}
Aman Madaan, Niket Tandon, Prakhar Gupta, Skyler Hallinan, Luyu Gao, Sarah
  Wiegreffe, Uri Alon, Nouha Dziri, Shrimai Prabhumoye, Yiming Yang, Shashank
  Gupta, Bodhisattwa~Prasad Majumder, Katherine Hermann, Sean Welleck, Amir
  Yazdanbakhsh, and Peter Clark.
\newblock {Self-Refine}: Iterative refinement with {Self-Feedback}.
\newblock In \emph{Advances in Neural Information Processing Systems},
  volume~36, pages 46534--46594. Curran Associates, Inc., 2023.
\newblock \doi{10.52202/075280-2019}.

\bibitem[Moher et~al.(2015)Moher, Shamseer, Clarke, Ghersi, Liberati,
  Petticrew, Shekelle, Stewart, and {PRISMA-P Group}]{moher2015prismap}
David Moher, Larissa Shamseer, Mike Clarke, Davina Ghersi, Alessandro Liberati,
  Mark Petticrew, Paul Shekelle, Lesley~A Stewart, and {PRISMA-P Group}.
\newblock Preferred reporting items for systematic review and meta-analysis
  protocols ({PRISMA-P}) 2015 statement.
\newblock \emph{Systematic Reviews}, 4\penalty0 (1):\penalty0 1, 2015.
\newblock \doi{10.1186/2046-4053-4-1}.

\bibitem[Munkhbat et~al.(2025)Munkhbat, Ho, Kim, Yang, Kim, and
  Yun]{munkhbat2025concise}
Tergel Munkhbat, Namgyu Ho, Seo~Hyun Kim, Yongjin Yang, Yujin Kim, and Se-Young
  Yun.
\newblock {Self-Training} elicits concise reasoning in large language models.
\newblock In \emph{Findings of the {A}ssociation for {C}omputational
  {L}inguistics: {ACL} 2025}, pages 25127--25152. Association for Computational
  Linguistics, 2025.
\newblock \doi{10.18653/v1/2025.findings-acl.1289}.

\bibitem[Ni et~al.(2024)Ni, Allamanis, Cohan, Deng, Shi, Sutton, and
  Yin]{ni2024next}
Ansong Ni, Miltiadis Allamanis, Arman Cohan, Yinlin Deng, Kensen Shi, Charles
  Sutton, and Pengcheng Yin.
\newblock {{NE}x{T}}: Teaching large language models to reason about code
  execution.
\newblock In \emph{Proceedings of the 41st International Conference on Machine
  Learning}, volume 235, pages 37929--37956. PMLR, 2024.
\newblock URL \url{https://proceedings.mlr.press/v235/ni24a.html}.

\bibitem[Page et~al.(2021)Page, McKenzie, Bossuyt, Boutron, Hoffmann, Mulrow,
  Shamseer, Tetzlaff, Akl, Brennan, Chou, Glanville, Grimshaw, Hróbjartsson,
  Lalu, Li, Loder, Mayo-Wilson, McDonald, McGuinness, Stewart, Thomas, Tricco,
  Welch, Whiting, and Moher]{page2021prisma}
Matthew~J Page, Joanne~E McKenzie, Patrick~M Bossuyt, Isabelle Boutron, Tammy~C
  Hoffmann, Cynthia~D Mulrow, Larissa Shamseer, Jennifer~M Tetzlaff, Elie~A
  Akl, Sue~E Brennan, Roger Chou, Julie Glanville, Jeremy~M Grimshaw, Asbjørn
  Hróbjartsson, Manoj~M Lalu, Tianjing Li, Elizabeth~W Loder, Evan
  Mayo-Wilson, Steve McDonald, Luke~A McGuinness, Lesley~A Stewart, James
  Thomas, Andrea~C Tricco, Vivian~A Welch, Penny Whiting, and David Moher.
\newblock The {PRISMA} 2020 statement: an updated guideline for reporting
  systematic reviews.
\newblock \emph{BMJ}, 372:\penalty0 n71, 2021.
\newblock \doi{10.1136/bmj.n71}.

\bibitem[Pang et~al.(2024)Pang, Yuan, Cho, He, Sukhbaatar, and
  Weston]{pang2024iterative}
Richard~Yuanzhe Pang, Weizhe Yuan, Kyunghyun Cho, He~He, Sainbayar Sukhbaatar,
  and Jason Weston.
\newblock Iterative reasoning preference optimization.
\newblock In \emph{Advances in Neural Information Processing Systems},
  volume~37, pages 116617--116637. Curran Associates, Inc., 2024.
\newblock \doi{10.52202/079017-3702}.

\bibitem[Peng et~al.(2026)Peng, Zhu, Wei, Zeng, Wang, He, and Yu]{peng2026sage}
Yulin Peng, Xinxin Zhu, Chenxing Wei, Nianbo Zeng, Leilei Wang, Ying~Tiffany
  He, and F.~Richard Yu.
\newblock {SAGE}: {Multi-Agent} {Self-Evolution} for {LLM} reasoning.
\newblock arXiv preprint arXiv:2603.15255, 2026.

\bibitem[Pustejovsky and Tipton(2018)]{pustejovsky2018small}
James~E. Pustejovsky and Elizabeth Tipton.
\newblock {Small-Sample} methods for {Cluster-Robust} variance estimation and
  hypothesis testing in fixed effects models.
\newblock \emph{Journal of Business \& Economic Statistics}, 36\penalty0
  (4):\penalty0 672--683, 2018.
\newblock \doi{10.1080/07350015.2016.1247004}.

\bibitem[Rafailov et~al.(2023)Rafailov, Sharma, Mitchell, Manning, Ermon, and
  Finn]{rafailov2023direct}
Rafael Rafailov, Archit Sharma, Eric Mitchell, Christopher~D Manning, Stefano
  Ermon, and Chelsea Finn.
\newblock Direct preference optimization: Your language model is secretly a
  reward model.
\newblock In \emph{Advances in Neural Information Processing Systems},
  volume~36, pages 53728--53741. Curran Associates, Inc., 2023.
\newblock \doi{10.52202/075280-2338}.

\bibitem[Rodgers and Pustejovsky(2021)]{rodgers2021evaluating}
Melissa~A. Rodgers and James~E. Pustejovsky.
\newblock Evaluating meta-analytic methods to detect selective reporting in the
  presence of dependent effect sizes.
\newblock \emph{Psychological Methods}, 26\penalty0 (2):\penalty0 141--160,
  2021.
\newblock \doi{10.1037/met0000300}.

\bibitem[Samanta et~al.(2025)Samanta, Magesh, Wu, Jain, Yu, Jiang, Vidolov,
  Sajda, Efroni, and Hassani]{samanta2025maca}
Ankur Samanta, Akshayaa Magesh, Runzhe Wu, Ayush Jain, Youliang Yu, Daniel
  Jiang, Boris Vidolov, Paul Sajda, Yonathan Efroni, and Kaveh Hassani.
\newblock {Self-Improvement} of language models by {Post-Training} on
  {Multi-Agent} debate.
\newblock arXiv preprint arXiv:2509.15172, 2025.

\bibitem[Schulman et~al.(2017)Schulman, Wolski, Dhariwal, Radford, and
  Klimov]{schulman2017proximal}
John Schulman, Filip Wolski, Prafulla Dhariwal, Alec Radford, and Oleg Klimov.
\newblock Proximal policy optimization algorithms.
\newblock arXiv preprint arXiv:1707.06347, 2017.

\bibitem[Shao et~al.(2026)Shao, Li, Xin, Geng, Wang, Oh, Du, Lambert, Min,
  Krishna, Tsvetkov, Hajishirzi, Koh, and Zettlemoyer]{shao2025spurious}
Rulin Shao, Shuyue~Stella Li, Rui Xin, Scott Geng, Yiping Wang, Sewoong Oh,
  Simon~Shaolei Du, Nathan Lambert, Sewon Min, Ranjay Krishna, Yulia Tsvetkov,
  Hannaneh Hajishirzi, Pang~Wei Koh, and Luke Zettlemoyer.
\newblock Spurious rewards: Rethinking training signals in {{RLVR}}.
\newblock In \emph{Proceedings of the 43rd International Conference on Machine
  Learning}, volume 306, pages 110167--110207. PMLR, 2026.
\newblock URL \url{https://proceedings.mlr.press/v306/shao26d.html}.

\bibitem[Shao et~al.(2024)Shao, Wang, Zhu, Xu, Song, Bi, Zhang, Zhang, Li, Wu,
  and Guo]{shao2024deepseekmath}
Zhihong Shao, Peiyi Wang, Qihao Zhu, Runxin Xu, Junxiao Song, Xiao Bi, Haowei
  Zhang, Mingchuan Zhang, Y.~K. Li, Y.~Wu, and Daya Guo.
\newblock {DeepSeekMath}: Pushing the limits of mathematical reasoning in open
  language models.
\newblock arXiv preprint arXiv:2402.03300, 2024.

\bibitem[Shumailov et~al.(2024)Shumailov, Shumaylov, Zhao, Papernot, Anderson,
  and Gal]{shumailov2024collapse}
Ilia Shumailov, Zakhar Shumaylov, Yiren Zhao, Nicolas Papernot, Ross Anderson,
  and Yarin Gal.
\newblock {AI} models collapse when trained on recursively generated data.
\newblock \emph{Nature}, 631\penalty0 (8022):\penalty0 755--759, 2024.
\newblock \doi{10.1038/s41586-024-07566-y}.

\bibitem[Singh et~al.(2024)Singh, Co-Reyes, Agarwal, Anand, Patil, Garcia, Liu,
  Harrison, Lee, Xu, Parisi, Kumar, Alemi, Rizkowsky, Nova, Adlam, Bohnet,
  Elsayed, Sedghi, Mordatch, Simpson, Gur, Snoek, Pennington, Hron, Kenealy,
  Swersky, Mahajan, Culp, Xiao, Bileschi, Constant, Novak, Liu, Warkentin,
  Bansal, Dyer, Neyshabur, Sohl-Dickstein, and Fiedel]{singh2023beyond}
Avi Singh, John~D Co-Reyes, Rishabh Agarwal, Ankesh Anand, Piyush Patil, Xavier
  Garcia, Peter~J Liu, James Harrison, Jaehoon Lee, Kelvin Xu, Aaron~T Parisi,
  Abhishek Kumar, Alexander~A Alemi, Alex Rizkowsky, Azade Nova, Ben Adlam,
  Bernd Bohnet, Gamaleldin~Fathy Elsayed, Hanie Sedghi, Igor Mordatch, Isabelle
  Simpson, Izzeddin Gur, Jasper Snoek, Jeffrey Pennington, Jiri Hron, Kathleen
  Kenealy, Kevin Swersky, Kshiteej Mahajan, Laura~A Culp, Lechao Xiao, Maxwell
  Bileschi, Noah Constant, Roman Novak, Rosanne Liu, Tris Warkentin, Yamini
  Bansal, Ethan Dyer, Behnam Neyshabur, Jascha Sohl-Dickstein, and Noah Fiedel.
\newblock Beyond human data: Scaling {Self-Training} for {Problem-Solving} with
  language models.
\newblock \emph{Transactions on Machine Learning Research}, 2024.
\newblock URL \url{https://openreview.net/forum?id=lNAyUngGFK}.

\bibitem[Singh et~al.(2025)Singh, Chakraborty, and Nambi]{singh2025sphere}
Joykirat Singh, Tanmoy Chakraborty, and Akshay Nambi.
\newblock {Self-Evolved} preference optimization for enhancing mathematical
  reasoning in small language models.
\newblock arXiv preprint arXiv:2503.04813, 2025.

\bibitem[Song et~al.(2025)Song, Zhang, Eisenach, Kakade, Foster, and
  Ghai]{song2025mind}
Yuda Song, Hanlin Zhang, Carson Eisenach, Sham Kakade, Dean Foster, and Udaya
  Ghai.
\newblock Mind the gap: Examining the {Self-Improvement} capabilities of large
  language models.
\newblock In \emph{International Conference on Learning Representations},
  volume 2025, pages 39894--39931, 2025.
\newblock URL
  \url{https://proceedings.iclr.cc/paper_files/paper/2025/hash/63943ee9fe347f3d95892cf87d9a42e6-Abstract-Conference.html}.

\bibitem[Stanley and Doucouliagos(2014)]{stanley2014meta}
T.~D. Stanley and Hristos Doucouliagos.
\newblock Meta-regression approximations to reduce publication selection bias.
\newblock \emph{Research Synthesis Methods}, 5\penalty0 (1):\penalty0 60--78,
  2014.
\newblock \doi{10.1002/jrsm.1095}.

\bibitem[Sun et~al.(2026)Sun, Liang, Zhang, Liu, and Teng]{sun2025theoretical}
Yifan Sun, Yushan Liang, Zhen Zhang, Xin Liu, and Jiaye Teng.
\newblock Theoretical modeling of large language model {Self-Improvement}
  training dynamics through {Solver-Verifier} gap.
\newblock In \emph{International Conference on Learning Representations},
  volume 2026, pages 18389--18425, 2026.
\newblock URL
  \url{https://proceedings.iclr.cc/paper_files/paper/2026/hash/1f6100363156cced8633f4e89dd8ceb1-Abstract-Conference.html}.

\bibitem[Tao et~al.(2024)Tao, Yu, Gu, and Shen]{tao2024codetranslation}
Qingxiao Tao, Tingrui Yu, Xiaodong Gu, and Beijun Shen.
\newblock Unraveling the potential of large language models in code
  translation: How far are we?
\newblock In \emph{2024 31st Asia-Pacific Software Engineering Conference
  (APSEC)}, pages 353--362. IEEE, 2024.
\newblock \doi{10.1109/apsec65559.2024.00046}.

\bibitem[Tipton(2015)]{tipton2015small}
Elizabeth Tipton.
\newblock Small sample adjustments for robust variance estimation with
  meta-regression.
\newblock \emph{Psychological Methods}, 20\penalty0 (3):\penalty0 375--393,
  2015.
\newblock \doi{10.1037/met0000011}.

\bibitem[Tipton and Pustejovsky(2015)]{tipton2015jebs}
Elizabeth Tipton and James~E. Pustejovsky.
\newblock {Small-Sample} adjustments for tests of moderators and model fit
  using robust variance estimation in {Meta-Regression}.
\newblock \emph{Journal of Educational and Behavioral Statistics}, 40\penalty0
  (6):\penalty0 604--634, 2015.
\newblock \doi{10.3102/1076998615606099}.

\bibitem[Viechtbauer(2010)]{viechtbauer2010metafor}
Wolfgang Viechtbauer.
\newblock Conducting {Meta-Analyses} in {R} with the metafor package.
\newblock \emph{Journal of Statistical Software}, 36\penalty0 (3):\penalty0
  1--48, 2010.
\newblock \doi{10.18637/jss.v036.i03}.

\bibitem[Wang et~al.(2025{\natexlab{a}})Wang, Cai, Zhong, Huang, Pan, Liu, and
  Wong]{wang2025srlm}
Hongru Wang, Deng Cai, Wanjun Zhong, Shijue Huang, Jeff~Z. Pan, Zeming Liu, and
  Kam-Fai Wong.
\newblock {Self-Reasoning} language models: Unfold hidden reasoning chains with
  few reasoning catalyst.
\newblock In \emph{Findings of the {A}ssociation for {C}omputational
  {L}inguistics: {ACL} 2025}, pages 5578--5596. Association for Computational
  Linguistics, 2025{\natexlab{a}}.
\newblock \doi{10.18653/v1/2025.findings-acl.291}.

\bibitem[Wang et~al.(2025{\natexlab{b}})Wang, Chen, Liao, Han, and
  Bai]{wang2025planlearn}
Tianlong Wang, Junzhe Chen, Weibin Liao, Xueting Han, and Jing Bai.
\newblock Teaching {LLMs} to plan, not just solve: Plan learning boosts {LLMs}
  generalization in reasoning tasks.
\newblock In \emph{Findings of the Association for Computational Linguistics:
  EMNLP 2025}, pages 8531--8545. Association for Computational Linguistics,
  2025{\natexlab{b}}.
\newblock \doi{10.18653/v1/2025.findings-emnlp.453}.

\bibitem[Wang et~al.(2025{\natexlab{c}})Wang, Deng, Ma, and Wang]{wang2025east}
Xiaoxuan Wang, Yihe Deng, Mingyu~Derek Ma, and Wei Wang.
\newblock {Entropy-Based} adaptive weighting for {Self-Training}.
\newblock arXiv preprint arXiv:2503.23913, 2025{\natexlab{c}}.

\bibitem[Wang et~al.(2022)Wang, Wei, Schuurmans, Le, Chi, Narang, Chowdhery,
  and Zhou]{wang2022selfconsistency}
Xuezhi Wang, Jason Wei, Dale Schuurmans, Quoc Le, Ed~Chi, Sharan Narang,
  Aakanksha Chowdhery, and Denny Zhou.
\newblock {Self-Consistency} improves chain of thought reasoning in language
  models.
\newblock arXiv preprint arXiv:2203.11171, 2022.

\bibitem[Wang et~al.(2026)Wang, Wang, Wang, Fang, Wang, Chu, Meng, Yang, Feng,
  Qin, Ye, and Zhang]{wang2025temporalselfrewarding}
Yidong Wang, Xin Wang, Cunxiang Wang, Junfeng Fang, Qiufeng Wang, Jianing Chu,
  Xuran Meng, Shu-Xun Yang, Andrew~Zhuoer Feng, Libo Qin, Wei Ye, and Shikun
  Zhang.
\newblock Temporal {Self-Rewarding} language models: Decoupling
  {Chosen-Rejected} via {Past-Future}.
\newblock In \emph{Proceedings of the 43rd International Conference on Machine
  Learning}, volume 306, pages 130838--130854. PMLR, 2026.
\newblock URL \url{https://proceedings.mlr.press/v306/wang26ik.html}.

\bibitem[Wang et~al.(2023)Wang, Kordi, Mishra, Liu, Smith, Khashabi, and
  Hajishirzi]{wang2023selfinstruct}
Yizhong Wang, Yeganeh Kordi, Swaroop Mishra, Alisa Liu, Noah~A. Smith, Daniel
  Khashabi, and Hannaneh Hajishirzi.
\newblock {Self-Instruct}: Aligning language models with {Self-Generated}
  instructions.
\newblock In \emph{Proceedings of the 61st Annual Meeting of the {A}ssociation
  for {C}omputational {L}inguistics (Volume 1: Long Papers)}, pages
  13484--13508. Association for Computational Linguistics, 2023.
\newblock \doi{10.18653/v1/2023.acl-long.754}.

\bibitem[Wu et~al.(2026)Wu, Li, Ma, Cao, Zhou, Cemri, Liu, Xiu, Yan, Zhao, Yu,
  Stoica, and Song]{wu2026benchevolver}
Yangzhen Wu, Aaron~J. Li, Wenjie Ma, Li~Cao, Ziheng Zhou, Mert Cemri, Shu Liu,
  Yuran Xiu, Chenxiao Yan, Haikun Zhao, Bin Yu, Ion Stoica, and Dawn Song.
\newblock {BenchEvolver}: Frontier task synthesis via {Solution-Centric}
  evolution.
\newblock arXiv preprint arXiv:2606.01286, 2026.

\bibitem[Wu et~al.(2025)Wu, Huang, Shi, Wang, Pu, Gao, Liu, Nan, Yuan, Zhang,
  Zhang, Du, Guo, Yin, Hu, and Chen]{wu2024inversecoder}
Yutong Wu, Di~Huang, Wenxuan Shi, Wei Wang, Yewen Pu, Lingzhe Gao, Shihao Liu,
  Ziyuan Nan, Kaizhao Yuan, Rui Zhang, Xishan Zhang, Zidong Du, Qi~Guo, Dawei
  Yin, Xing Hu, and Yunji Chen.
\newblock {InverseCoder}: Self-improving {Instruction-Tuned} code {LLMs} with
  {Inverse-Instruct}.
\newblock \emph{Proceedings of the AAAI Conference on Artificial Intelligence},
  39\penalty0 (24):\penalty0 25525--25533, 2025.
\newblock \doi{10.1609/aaai.v39i24.34742}.

\bibitem[Xie et~al.(2024)Xie, Goyal, Zheng, Kan, Lillicrap, Kawaguchi, and
  Shieh]{xie2024mctsdpo}
Yuxi Xie, Anirudh Goyal, Wenyue Zheng, Min-Yen Kan, Timothy~P. Lillicrap, Kenji
  Kawaguchi, and Michael Shieh.
\newblock {Monte} {Carlo} tree search boosts reasoning via iterative preference
  learning.
\newblock arXiv preprint arXiv:2405.00451, 2024.

\bibitem[Yang et~al.(2026)Yang, Zhu, Wang, Zheng, Ma, Chen, Song, Wang, Zhao,
  and Chen]{yang2025trapo}
Shenzhi Yang, Guangcheng Zhu, Haobo Wang, Xing Zheng, Yingfan Ma, Zhongqi Chen,
  Bowen Song, Weiqiang Wang, Junbo Zhao, and Gang Chen.
\newblock {TraPO}: {A} {Semi-Supervised} reinforcement learning framework for
  boosting {LLM} reasoning.
\newblock In \emph{International Conference on Learning Representations},
  volume 2026, pages 115067--115102, 2026.
\newblock URL
  \url{https://proceedings.iclr.cc/paper_files/paper/2026/hash/bb290ccaacc433da7ec192e6c4d909b3-Abstract-Conference.html}.

\bibitem[Yeom et~al.(2026)Yeom, Sok, Park, Park, and Kim]{yeom2026epicar}
Jewon Yeom, Jaewon Sok, Seonghyeon Park, Jeongjae Park, and Taesup Kim.
\newblock {{E}pi{C}a{R}}: Knowing what you don{'}t know matters for better
  reasoning in {{LLM}s}.
\newblock In \emph{Proceedings of the 64th Annual Meeting of the {A}ssociation
  for {C}omputational {L}inguistics (Volume 1: Long Papers)}, pages
  22414--22443. Association for Computational Linguistics, 2026.
\newblock \doi{10.18653/v1/2026.acl-long.1026}.

\bibitem[Yu et~al.(2024)Yu, Peng, Tian, Song, Mi, and Yu]{yu2024siam}
Dian Yu, Baolin Peng, Ye~Tian, Linfeng Song, Haitao Mi, and Dong Yu.
\newblock {SIaM}: {Self-Improving} {Code-Assisted} mathematical reasoning of
  large language models.
\newblock arXiv preprint arXiv:2408.15565, 2024.

\bibitem[Yuan et~al.(2026)Yuan, Xu, Tan, Yi, Guang, Long, Hui, Li, Chen, Zhao,
  Zhang, Yu, and Wang]{yuan2025marshal}
Huining Yuan, Zelai Xu, Zheyue Tan, Xiangmin Yi, Mo~Guang, Kaiwen Long, Haojia
  Hui, Boxun Li, Xinlei Chen, Bo~Zhao, Xiao-Ping Zhang, Chao Yu, and Yu~Wang.
\newblock {MARSHAL}: Incentivizing {Multi-Agent} reasoning via {Self-Play} with
  strategic {LLMs}.
\newblock In \emph{International Conference on Learning Representations},
  volume 2026, pages 6209--6236, 2026.
\newblock URL
  \url{https://proceedings.iclr.cc/paper_files/paper/2026/hash/0b1b52b624ce69e0241eac91f8df0bce-Abstract-Conference.html}.

\bibitem[Yuan et~al.(2024)Yuan, Pang, Cho, Li, Sukhbaatar, Xu, and
  Weston]{yuan2024selfrewarding}
Weizhe Yuan, Richard~Yuanzhe Pang, Kyunghyun Cho, Xian Li, Sainbayar
  Sukhbaatar, Jing Xu, and Jason~E Weston.
\newblock {Self-Rewarding} language models.
\newblock In \emph{Proceedings of the 41st International Conference on Machine
  Learning}, volume 235, pages 57905--57923. PMLR, 2024.
\newblock URL \url{https://proceedings.mlr.press/v235/yuan24d.html}.

\bibitem[Yuan and Xie(2025)]{yuan2025dpsdp}
Yurun Yuan and Tengyang Xie.
\newblock Reinforce {{LLM}} reasoning through {Multi-Agent} reflection.
\newblock In \emph{Proceedings of the 42nd International Conference on Machine
  Learning}, volume 267, pages 73701--73731. PMLR, 2025.
\newblock URL \url{https://proceedings.mlr.press/v267/yuan25l.html}.

\bibitem[Yuan et~al.(2023)Yuan, Yuan, Li, Dong, Lu, Tan, Zhou, and
  Zhou]{yuan2023rft}
Zheng Yuan, Hongyi Yuan, Chengpeng Li, Guanting Dong, Keming Lu, Chuanqi Tan,
  Chang Zhou, and Jingren Zhou.
\newblock Scaling relationship on learning mathematical reasoning with large
  language models.
\newblock arXiv preprint arXiv:2308.01825, 2023.

\bibitem[Yue et~al.(2025)Yue, Chen, Lu, Zhao, Wang, Yue, Song, and
  Huang]{yue2025does}
Yang Yue, Zhiqi Chen, Rui Lu, Andrew Zhao, Zhaokai Wang, Yang Yue, Shiji Song,
  and Gao Huang.
\newblock Does reinforcement learning really incentivize reasoning capacity in
  {LLMs} beyond the base model?
\newblock In \emph{Advances in Neural Information Processing Systems}, volume
  38, Main Conference, pages 57654--57689. Curran Associates, Inc., 2025.
\newblock \doi{10.52202/085713-1933}.

\bibitem[Zelikman et~al.(2022)Zelikman, Wu, Mu, and Goodman]{zelikman2022star}
Eric Zelikman, Yuhuai Wu, Jesse Mu, and Noah Goodman.
\newblock {STaR}: Bootstrapping reasoning with reasoning.
\newblock In \emph{Advances in Neural Information Processing Systems},
  volume~35, pages 15476--15488. Curran Associates, Inc., 2022.
\newblock \doi{10.52202/068431-1126}.

\bibitem[Zelikman et~al.(2023)Zelikman, Lorch, Mackey, and
  Kalai]{zelikman2023selftaught}
Eric Zelikman, Eliana Lorch, Lester Mackey, and Adam~Tauman Kalai.
\newblock {Self-Taught} optimizer ({STOP}): Recursively {Self-Improving} code
  generation.
\newblock arXiv preprint arXiv:2310.02304, 2023.

\bibitem[Zelikman et~al.(2024)Zelikman, Harik, Shao, Jayasiri, Haber, and
  Goodman]{zelikman2024quietstar}
Eric Zelikman, Georges Harik, Yijia Shao, Varuna Jayasiri, Nick Haber, and
  Noah~D. Goodman.
\newblock {Quiet-STaR}: Language models can teach themselves to think before
  speaking.
\newblock arXiv preprint arXiv:2403.09629, 2024.

\bibitem[Zhang et~al.(2026{\natexlab{a}})Zhang, Hu, Lu, Lange, and
  Clune]{zhang2026darwin}
Jenny Zhang, Shengran Hu, Cong Lu, Robert Lange, and Jeff Clune.
\newblock {Darwin} {G\"{o}del} {Machine}: {Open-Ended} evolution of
  {Self-Improving} agents.
\newblock In \emph{International Conference on Learning Representations},
  volume 2026, pages 104223--104294, 2026{\natexlab{a}}.
\newblock URL
  \url{https://proceedings.iclr.cc/paper_files/paper/2026/hash/aa5f5e6eb6f613ec412f1d948dfa21a5-Abstract-Conference.html}.

\bibitem[Zhang et~al.(2025{\natexlab{a}})Zhang, Yao, Lai, Huang, Fang, Tao,
  Song, and Liu]{zhang2025rftt}
Kongcheng Zhang, Qi~Yao, Baisheng Lai, Jiaxing Huang, Wenkai Fang, Dacheng Tao,
  Mingli Song, and Shunyu Liu.
\newblock Reasoning with reinforced functional token tuning.
\newblock arXiv preprint arXiv:2502.13389, 2025{\natexlab{a}}.

\bibitem[Zhang et~al.(2025{\natexlab{b}})Zhang, Yu, Pan, Jin, Fu, Cai, Lin, and
  Ye]{zhang2025tokensqueeze}
Yuxiang Zhang, Zhengxu Yu, Weihang Pan, Zhongming Jin, Qiang Fu, Deng Cai,
  Binbin Lin, and Jieping Ye.
\newblock {TokenSqueeze}: {Performance-Preserving} compression for reasoning
  {LLMs}.
\newblock In \emph{Advances in Neural Information Processing Systems}, volume
  38, Main Conference, pages 91516--91539. Curran Associates, Inc.,
  2025{\natexlab{b}}.
\newblock \doi{10.52202/085713-3062}.

\bibitem[Zhang et~al.(2026{\natexlab{b}})Zhang, Zhu, Ge, Zhao, Zhou, Li, Feng,
  Yao, and Han]{zhang2025corewarding}
Zizhuo Zhang, Jianing Zhu, Xinmu Ge, Zihua Zhao, (Andrew)~Zhanke Zhou, Xuan Li,
  Xiao Feng, Jiangchao Yao, and Bo~Han.
\newblock Co-rewarding: Stable self-supervised {RL} for eliciting reasoning in
  large language models.
\newblock In \emph{International Conference on Learning Representations},
  volume 2026, pages 82520--82558, 2026{\natexlab{b}}.
\newblock URL
  \url{https://proceedings.iclr.cc/paper_files/paper/2026/hash/8587c39571f3e327725e2812749a9389-Abstract-Conference.html}.

\bibitem[Zhao et~al.(2025{\natexlab{a}})Zhao, Wu, Yue, Wu, Xu, Lin, Wang, Wu,
  Zheng, and Huang]{zhao2025absolute}
Andrew Zhao, Yiran Wu, Yang Yue, Tong Wu, Quentin Xu, Matthieu Lin, Shenzhi
  Wang, Qingyun Wu, Zilong Zheng, and Gao Huang.
\newblock {Absolute} {Zero}: Reinforced self-play reasoning with {Zero} data.
\newblock In \emph{Advances in Neural Information Processing Systems}, volume
  38, Main Conference, pages 105816--105879. Curran Associates, Inc.,
  2025{\natexlab{a}}.
\newblock \doi{10.52202/085713-3534}.

\bibitem[Zhao et~al.(2025{\natexlab{b}})Zhao, Xu, Wang, Chen, Jin, Tan, Lin,
  Yu, Zhao, He, Wang, Fang, Chandar, and Zhu]{zhao2025spoc}
Xutong Zhao, Tengyu Xu, Xuewei Wang, Zhengxing Chen, Di~Jin, Liang Tan,
  Yen-Ting Lin, Zishun Yu, Zhuokai Zhao, Yun He, Sinong Wang, Han Fang, Sarath
  Chandar, and Chen Zhu.
\newblock Boosting {LLM} reasoning via spontaneous {Self-Correction}.
\newblock arXiv preprint arXiv:2506.06923, 2025{\natexlab{b}}.

\bibitem[Zheng et~al.(2023)Zheng, Chiang, Sheng, Zhuang, Wu, Zhuang, Lin, Li,
  Li, Xing, Zhang, Gonzalez, and Stoica]{zheng2023judging}
Lianmin Zheng, Wei-Lin Chiang, Ying Sheng, Siyuan Zhuang, Zhanghao Wu, Yonghao
  Zhuang, Zi~Lin, Zhuohan Li, Dacheng Li, Eric Xing, Hao Zhang, Joseph
  Gonzalez, and Ion Stoica.
\newblock Judging {LLM-as-a-Judge} with {MT-Bench} and {Chatbot} {Arena}.
\newblock In \emph{Advances in Neural Information Processing Systems},
  volume~36, pages 46595--46623. Curran Associates, Inc., 2023.
\newblock \doi{10.52202/075280-2020}.

\bibitem[Zhoubian et~al.(2025)Zhoubian, Zhang, and Tang]{zhoubian2025restrl}
Sining Zhoubian, Dan Zhang, and Jie Tang.
\newblock {ReST-RL}: Reinforcing {LLM} reasoning through unified
  {Self-Training} and {Value-Guided} search.
\newblock arXiv preprint arXiv:2508.19576, 2025.

\bibitem[Zuo et~al.(2025)Zuo, Zhang, Sheng, Qu, Cui, Zhu, Li, Zhang, Long, Hua,
  Qi, Sun, Ma, Yuan, Ding, and Zhou]{zuo2025ttrl}
Yuxin Zuo, Kaiyan Zhang, Li~Sheng, Shang Qu, Ganqu Cui, Xuekai Zhu, Haozhan Li,
  Yuchen Zhang, Xinwei Long, Ermo Hua, Biqing Qi, Youbang Sun, Zhiyuan Ma,
  Lifan Yuan, Ning Ding, and Bowen Zhou.
\newblock {TTRL}: {Test-Time} reinforcement learning.
\newblock In \emph{Advances in Neural Information Processing Systems}, volume
  38, Main Conference, pages 131459--131483. Curran Associates, Inc., 2025.
\newblock \doi{10.52202/085713-4376}.

\end{thebibliography}
